\documentclass[lettersize,journal]{IEEEtran}

\usepackage{silence}
\usepackage{cite}
\usepackage{amsmath,amssymb,amsfonts,bm}
\usepackage{algorithmic}
\usepackage{array}
\usepackage[caption=false,font=normalsize,labelfont=sf,textfont=sf]{subfig}
\usepackage{textcomp}
\usepackage{stfloats}
\usepackage{url}
\usepackage{verbatim}
\usepackage{graphicx}
\usepackage{balance}
\usepackage{booktabs}
\usepackage{microtype}
\usepackage[dvipsnames]{xcolor}
\usepackage{tikz}
\usetikzlibrary{arrows.meta,positioning}
\usepackage[hidelinks]{hyperref}
\graphicspath{{images/}}

\newcommand{\Normal}{\mathcal{N}}
\newcommand{\diag}{\operatorname{diag}}
\newcommand{\KL}{D_{\mathrm{KL}}}
\newcommand{\pa}{\operatorname{pa}}

\newcommand{\rqresult}[2]{\shortstack{$#1$\\$(#2)$}}

\usepackage{xspace}

\makeatletter
\newcommand{\shortsectionBfSpacing}{%
  \vspace{0.5\topsep}%
}
\makeatother

\makeatletter
\newcommand{\shortsectionItSpacing}{%
  \vspace{0.3\topsep}%
}
\makeatother

\newcommand{\shortsectionBf}[1]{%
    \shortsectionBfSpacing
    \noindent\textbf{#1}.\enspace
}

\newcommand{\shortsectionIt}[1]{%
    \shortsectionItSpacing
    \noindent\textit{#1}.\enspace
}

\usepackage{tikz}

\usepackage{ifthen}
\newif\ifcomments
\commentstrue

\usepackage{xcolor}

\newcommand{\model}{PIC-VAE\xspace}

\def\BibTeX{{\rm B\kern-.05em{\sc i\kern-.025em b}\kern-.08em
    T\kern-.1667em\lower.7ex\hbox{E}\kern-.125emX}}

\begin{document}
\title{\model: A Physics-Informed Causal Variational Autoencoder for Real-Time Anomaly Detection}

\author{Jayanth Shreekumar and Sabine Brunswicker%
\thanks{This work has been submitted to the IEEE for possible publication. Copyright may be transferred without notice, after which this version may no longer be accessible.}%
\thanks{Jayanth Shreekumar's affiliation is Electrical and Computer Engineering, Purdue University, West Lafayette, USA (e-mail: jshreeku@purdue.edu).}%
\thanks{Sabine Brunswicker's affiliation is Polytechnic Institute, Purdue University, West Lafayette, USA (e-mail: sbrunswi@purdue.edu).}}

\maketitle

\begin{abstract}
Sparse, noisy, and unlabeled data make anomaly detection in complex physics systems a challenge. Furthermore, black-box time-series models struggle to distinguish true anomalies from expected discontinuities arising from changes in system dynamics, as they do not explicitly capture the causal relationships among system variables that govern the underlying nonlinear physical mechanisms. To address this gap, we introduce \textbf{\model}, a physics-informed causal generative model for real-time anomaly detection that combines a variational autoencoder 
with a state-space structural causal model (SCM) that encodes the functional relationship of the system's physics. Physical priors 
constrain latent-state dependencies, while learned nonlinear mechanisms capture 
unknown causal interactions and temporal evolution. A structure-aware gated 
propagation mechanism enables context-only reconstruction for anomaly 
scoring and missing-measurement recovery. \model also supports counterfactual 
``what-if'' analyses for human-in-the-loop diagnosis.
We evaluate \model on real-world heavy-lift drone telemetry and the
DAMADICS industrial actuator benchmark. On the drone data, we obtain lower
nominal prediction errors than a fine-tuned Moirai transformer
baseline. Ablations show that gated
state propagation helps sustain anomaly detection under persistent corruption.
On DAMADICS, we adapt the graph and retrain \model to detect
annotated real-world actuator faults. These results demonstrate that the \model framework's potential of integrating physical causal knowledge with deep generative learning for robust anomaly detection across complex cyber-physical systems.
\end{abstract}


\section{Introduction}
\label{sec:introduction}
\begin{figure}[t]
\centering
\includegraphics[width=0.95\columnwidth]{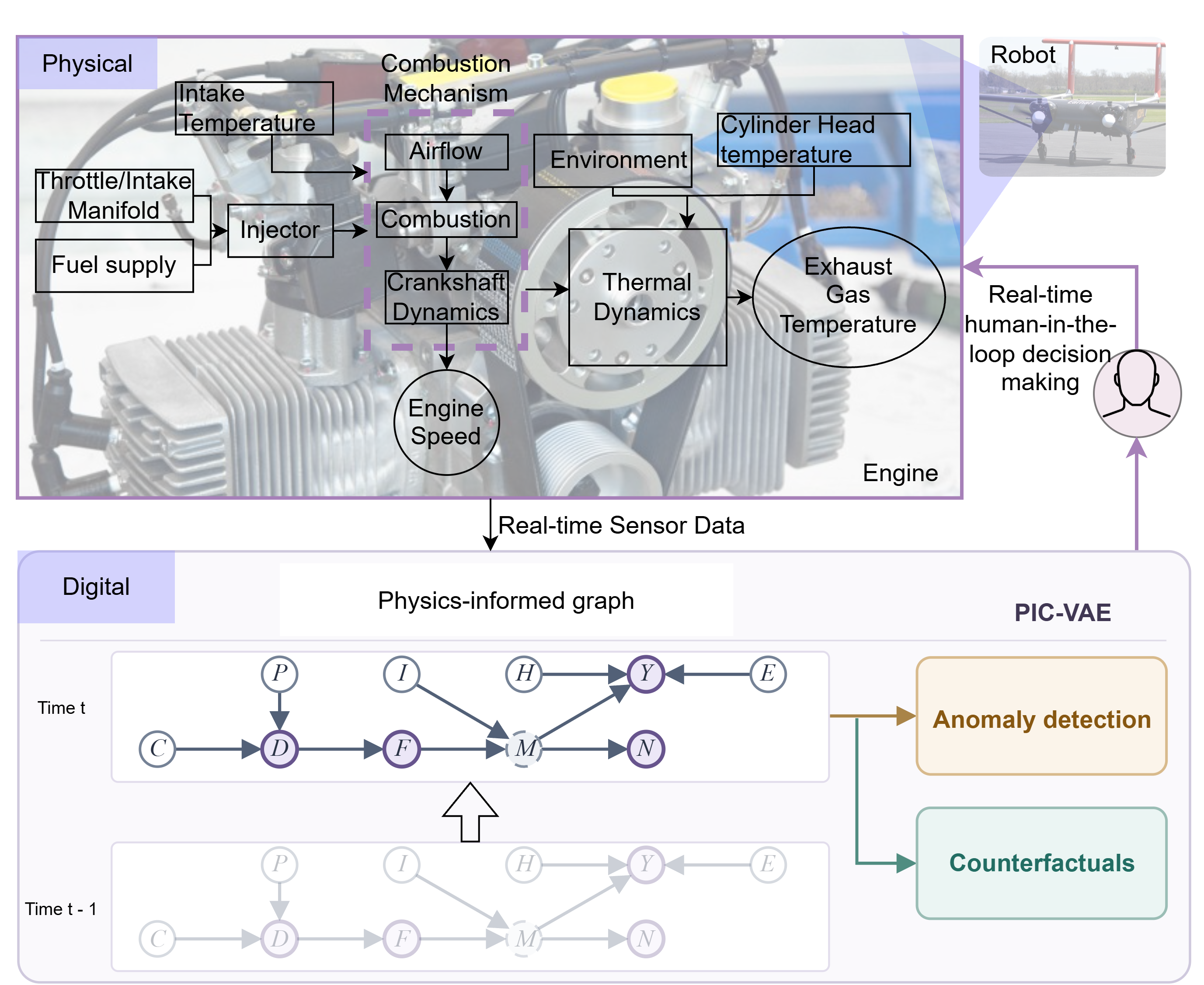}
\caption{\textbf{Overview.} \model uses graph-structured latent states for 
digital twinning, anomaly detection, and model-based counterfactual reasoning.}
\label{fig:overview}
\end{figure}

Real-time anomaly detection based on historical time-series data in complex multi-physics and multi-component systems such as engines, aircraft, and drones is an important task that has recently attracted increased interest in both academic and industrial research \cite{darban2024deep,boniol2024dive,chen2025lftsad}. However, in many empirical settings, the historical data available typically rarely contain anomalies, rendering established supervised learning methods obsolete \cite{xu2022anomalytransformer}. Black-box time-series models, which rely primarily on learned temporal autoregressive dependencies, may also struggle to distinguish physics-driven discontinuities from genuine anomalies. As a result, they are unable to distinguish discontinuities inherent to the underlying physics from true anomalies. For example, while a temporary failure in a subsystem, such as the fueling system, can induce a discontinuity in the engine's exhaust gas temperature, a change in the control input may also lead to its increase. Such expected discontinuities should not be classified as anomalies~\cite{gupta2018open}. 

Physics-informed machine learning (PIML) ~\cite{karniadakis2021} offers 
an alternative to black-box time-series prediction by incorporating prior physics knowledge into learning-based methods for anomaly detection~\cite{national_academies_foundational_2024, kapoor2024beampinn, huang2024lithpinn, wang2025batterypinn}. Integrating data-driven learning with prior physical knowledge has emerged as a promising approach to modeling physical systems ~\cite{kapteyn2021predictivedigitaltwins,wang2024digitaltwinrobot}. Many established physics-informed learning methods seek to
identify a symbolic form of the governing equations based on prior physics knowledge of the underlying equations ~\cite{huang2021digitaltwin,Nath2024DigitalTwin,brunton_discovering_2016}. However, many systems and their subsystems are only partially observable because measurements may be low-fidelity or noisy, and sensors may be unavailable or limited in number across subsystems, restricting the variables that can be observed.~\cite{li2025pgmtkd, joshi2005information}. Low fidelity, for example, makes it impossible to observe high frequency dynamics, given the lack of excitation of the system states during measurement. Gas-engine failures, for example, involve coupled fluid, thermal, and kinematic processes with nonlinear dynamics on several scales~\cite{ErikssonNielsen2014MVEM,ainouzMeanValueModel2009}. 

As a result, scholars have turned to reduced order modeling (ROMs) in order to build surrogate modelsfor predicting system states~\cite{kapteyn2020toward, feng2024rom}. In such cases, modeling the system's dynamics symbolically based on first-principles physics knowledge is challenging. Thus, researchers have used probabilistic graphical models (PGMs) and Bayesian networks to approximate relationships among system measurements as conditional probability distributions rather than deterministic functional relationships \cite{kapteyn_probabilistic_2021}.  Posterior distributions conditioned on particular system states can, in turn, support sensitivity analysis and uncertainty quantification~\cite{wang2022process}. However, PGMs and causal Bayesian networks may encode stochasticity in their conditional relationships without clearly distinguishing the deterministic causal  mechanisms linking variables from exogenous noise, making it difficult to distinguish expected system behavior from anomalous discontinuities or distribution shifts arising from interacting system processes. Thus, this paper asks the following \textbf{research question:} \emph{How can we incorporate prior known functional relationships about the system's underlying physics in graphical surrogate models 1) to predict true anomalies and 2) perform counterfactual real-time interventions to simulate alternative states? }

To answer these questions, this paper builds on the emerging stream of research on causal representation learning and structural generative causal models (SCMs) \cite{scholkopf2021causalrep, pearl2009,cheng2025causal}, where scholars combine generative 
neural networks with structural causal models (SCMs) to approximate non-linear functions of a PGM
to reconstruct system states through functional relationships among latent variables that are distinct from external noise. We introduces \model, a data-driven, 
physics-informed causal generative model, in the form of a "digital twin" for anomaly detection and counterfactual intervention in complex multi-physics systems. Our graph-structured state-space SCM-VAE (\model) combines a variational 
autoencoder (VAE)~\cite{kingma2014vae} with a structural causal model (SCM) 
using sensor-aligned latent system states and temporal self-dependence. 
Context-only predictions support recovery of missing or untrusted measurements 
and electronic sensor-level anomaly scoring, while structural mechanisms support model-based 
interventions and counterfactuals. We evaluate \model directly on nominal engine telemetry recorded from $47$ 
flights totaling approximately $110$ hours collected during real-world operations 
of a heavy-lift drone.
We further assess generalizability of \model to other physical systems, 
adapting the graph and retraining the same architecture for
nominal prediction and real-world labeled anomaly detection on
the DAMADICS industrial actuator dataset~\cite{bartys2006damadics}.

\noindent\textbf{Contributions:}
Our primary methodological contribution is a physics-informed, causal,
generative learning framework that integrates physically constrained latent structural mechanisms with variational learning and gated state propagation.
Specifically, \model makes four principal contributions:

\textbf{1.} We design and validate a novel physics-informed, graph-structured
generative learning framework for real-time unsupervised anomaly
detection. The framework incorporates prior physical knowledge
through a causal graph that constrains latent-state dependencies,
while learning \emph{nonlinear} structural mechanisms governing
system dynamics.

\textbf{2.} We introduce a novel structure-aware gated latent-state propagation
mechanism for robust anomaly detection under persistent sensor
corruption. On real-world drone telemetry, \model achieves a
$91.71\%$ episode detection rate while limiting the maximum
nodewise false-positive rate on clean data to $0.17\%$.
We assess the contribution of this mechanism through comparisons
with ungated and oracle-gated propagation.

\textbf{3.} We develop a counterfactual reasoning pipeline for ``what-if''
analysis to support human-in-the-loop diagnosis, evaluated using
matched observational transitions.

\textbf{4.} We train and evaluate \model on noisy, real-world telemetry from
a gas engine powering a heavy-lift drone, including comparisons
with a temporal-only VAE and Moirai, a foundation model for
time-series prediction. We conduct extensive sensitivity analyses
of sampling rate, observation-window duration, and latent
dimensionality. We further evaluate \model on the DAMADICS
industrial actuator benchmark, using annotated real-world faults
to assess its applicability to a distinct physical system.

\section{Related Work}
This research contributes to three complementary streams of research: 1) Anomaly Detection, 2) Physics-informed Machine Learning and 3) Causal Representation Learning. We will briefly review each stream separately.

\shortsectionBf{Anomaly Detection}
Surveys of time-series anomaly detection cover reconstruction, forecasting,
and density-based approaches~\cite{boniol2024dive,blazquez2021,darban2024deep}.
Representative deep models include CNN-based forecasting in
DeepAnT~\cite{munir2019deepant} and association-discrepancy detection in
Anomaly Transformer~\cite{xu2022anomalytransformer}. 
SISVAE~\cite{li2021sisvae}, a generative model, 
used recurrent variational modeling to parameterize the mean and variance of
each time step. LFTSAD~\cite{chen2025lftsad} uses lightweight MLP
branches and point-level and sequence-level reconstruction discrepancies.
Robotics applications include flow-based anomaly detection on
voraus-AD~\cite{brockmann_voraus-ad_2023}, multimodal LSTM-VAE monitoring
for robot-assisted feeding~\cite{park2018lstmvae}, and prediction-based
monitoring of delivery drones~\cite{sindhwani_unsupervised_2020}.
 However, these models lack explicit system-level
causal mechanisms for intervention analysis, instead relying on temporal correlations to represent system state. In contrast, \model uses a physics-informed
SCM to assess the predicted effects of control changes, helping
users investigate possible responses to anomalies.

\shortsectionBf{Physics-Informed and Reduced-Order Modeling} 
Physics-informed digital twin modeling combine physics knowledge with
continuous data updates to track system state and behavior without
complete first-principles
models~\cite{national_academies_foundational_2024,sharma_digital_2022,huang2021digitaltwin,kapteyn_probabilistic_2021}. 
SINDy discovers governing equations~\cite{brunton_discovering_2016}, while 
PINNs enforce differential-equation constraints on a model. 
Causal graphical models encode structural dependencies and learn 
unknown nonlinear mechanisms for interpretable 
prediction~\cite{kapteyn_probabilistic_2021}. 
These approaches support decisions throughout the robot 
lifecycle~\cite{qin_robot_2026}.
CGSTAE~\cite{zhang2026cgstae} combines knowledge-constrained causal graph
learning with graph-convolutional LSTM reconstruction to 
perform time-series reconstruction for process monitoring. Zhang et
al.~\cite{zhang2026causalityaware} combine domain-guided causal-graph
validation with adversarial monitoring and causal-path diagnosis.
These studies motivate incorporating subsystem dependencies into
prediction and fault monitoring.

\shortsectionBf{Causal Generative Models}
Deep SCMs~\cite{pawlowski2020} combine learned mechanisms with noise
inference for tractable counterfactual generation.
CausalVAE~\cite{yang2021causalvae} and SCM-VAE~\cite{komanduri2022scmvae}
embed causal relationships in VAE representations and
ICM-VAE~\cite{komanduri2024icmvae} uses normalizing flows and an
auxiliary-label-informed prior for causal disentanglement.
Temporal methods (e.g. LEAP~\cite{yao2022leap}, CITRIS~\cite{lippe2022citris})
exploit sequential structure for identifiability under additional
constraints.

\section{Methodology}

\shortsectionBf{Preliminaries}
We briefly review the graphical and probabilistic concepts underlying
\model.

\shortsectionIt{Bayesian networks and structural causal models}
A directed acyclic graph (DAG) $\mathcal G=(V,E)$ represents variables as
nodes $V$ and dependencies as directed edges $E$. The parent set
$\pa(i)=\{j:(j,i)\in E\}$ contains the direct predecessors of node $i$, and
its acyclic nature ensures that there is no directed path from a node to itself.
A Bayesian network (BN) consists of a DAG and a
conditional distribution for each node given its parents, which together
factorize the joint distribution~\cite{pearl2009}.

A structural causal model (SCM)~\cite{pearl2009} augments a DAG with a structural 
assignment for each
variable:
\begin{equation}
\bm z_i=f_i\!\left(\{\bm z_j:j\in\pa(i)\},\bm\epsilon_i\right),
\qquad i\in V.
\label{eq:prelim-scm}
\end{equation}
Here $f_i$ is a mechanism and $\bm\epsilon_i$ is an exogenous variable
representing influences outside the modeled set of nodes. A distribution
over the exogenous variables is assigned and completes the model.
Unlike the BN factorization alone, the structural assignments specify how each
node is generated from its parents and an exogenous input. In \model, these
inputs are learned latent innovations $\epsilon$. Probabilistic
onditioning on a variable $C=c$, denoted $p(\dots | C=c)$ restricts attention to observed
cases with that value, whereas intervening with $\operatorname{do}(C=c)$,
denoted $p(\dots | do(C = c))$
replaces $C$'s usual assignment $f_C$ and propagates the change through downstream
mechanisms. Clearly, these quantities can differ when common causes influence both $C$ and an outcome. While a causally interpreted BN can also represent an intervention
by fixing $C=c$ and omitting its conditional factor from the factorization
(called the truncated factorization), the SCM's contribution is to make the mechanisms
underlying this operation explicit~\cite{pearl2009}. For counterfactuals,
exogenous inputs inferred from an observed trajectory can be
reused after changing the action to ask how that same case would have evolved
under the alternative~\cite{pearl2009}.

\shortsectionIt{Variational autoencoders}
In a VAE~\cite{kingma2014vae}, observed data $\bm x$ are
generated from latents $\bm z$ according to the joint model
\begin{equation*}
p_\theta(\bm x,\bm z)=p_\theta(\bm x\mid\bm z)p_\theta(\bm z),
\end{equation*}
where $\theta$ denotes unknown generative model parameters and
$p_\theta(\bm z)$ is the latent prior. Learning this joint model aims to
estimate the marginal data density $p_\theta(\bm x)$ and the posterior
$p_\theta(\bm z\mid\bm x)$ describing the underlying factors of variation.
A variational encoder $q_\phi(\bm z\mid\bm x)$ approximates the posterior,
and training minimizes the negative evidence lower bound (ELBO):
\begin{equation*}
\begin{aligned}
\mathcal J(\bm x)
&=-\mathbb E_{q_\phi(\bm z\mid\bm x)}
  [\log p_\theta(\bm x\mid\bm z)]
+\KL\!\left[q_\phi(\bm z\mid\bm x)\,\|\,p_\theta(\bm z)\right]
\end{aligned}
\label{eq:prelim-elbo}
\end{equation*}

\shortsectionIt{Normalizing flows}
A normalizing flow transforms a simple base random variable
$\bm\epsilon\sim p_\epsilon$ into $\bm z=T_\psi(\bm\epsilon)$ through an
invertible map with a differentiable
inverse~\cite{rezende2015flows,papamakarios2021}. Its density follows from
the change-of-variables formula:
\begin{equation*}
\log p_z(\bm z)=\log p_\epsilon(\bm\epsilon)
-\log\left|\det\frac{\partial T_\psi(\bm\epsilon)}
{\partial\bm\epsilon}\right|.
\label{eq:prelim-flow}
\end{equation*}
The determinant accounts for local expansion or contraction of volume
under the transformation.

\shortsectionBf{Problem Setting}
We define the observations, objectives, graph structure, and assumptions underlying \model.

\shortsectionIt{Observations and objectives}
Let $\bm x_t\in\mathbb R^C$ be a vector  at sample $t$  with
$\bm x_{i,t}\in\mathbb R^{C_i}$ containing data from sensor channels assigned to node $i$.
We form possibly overlapping data
windows $W_{i,k}=[\bm x_{i,t_k},\ldots,\bm x_{i,t_k+L-1}]\in\mathbb R^{C_i\times L}$ of 
length $L$ starting at $t_k$.
Our objectives are prediction through reconstruction, 
anomaly detection, and model-based counterfactual generation.

\shortsectionIt{Graph structure}
A fixed, physics-informed directed acyclic 
graph $\mathcal G=(V,E)$ specifies
cross-node dependencies. Observed nodes $i\in\mathcal O\subseteq V$ have 
associated measurements and optional deterministic 
nodes $i\in\mathcal D=V\setminus\mathcal O$ represent unmeasured 
intermediate mechanisms as learned latent states that are purely computed from their parents 
and previous state. The monitored set $\mathcal T\subseteq\mathcal O$ 
contains the non-root nodes used for masked predictions and anomaly decisions. 

\shortsectionIt{Assumptions}
We assume that the graph supplied from domain knowledge is correct, data
channels from the different electronic sensors are temporally aligned, and that the measurements
at root nodes are available and reliable during inference, 
providing trusted context for downstream monitoring.

\begin{figure*}[t]
\centering
\includegraphics[width=0.95\textwidth]{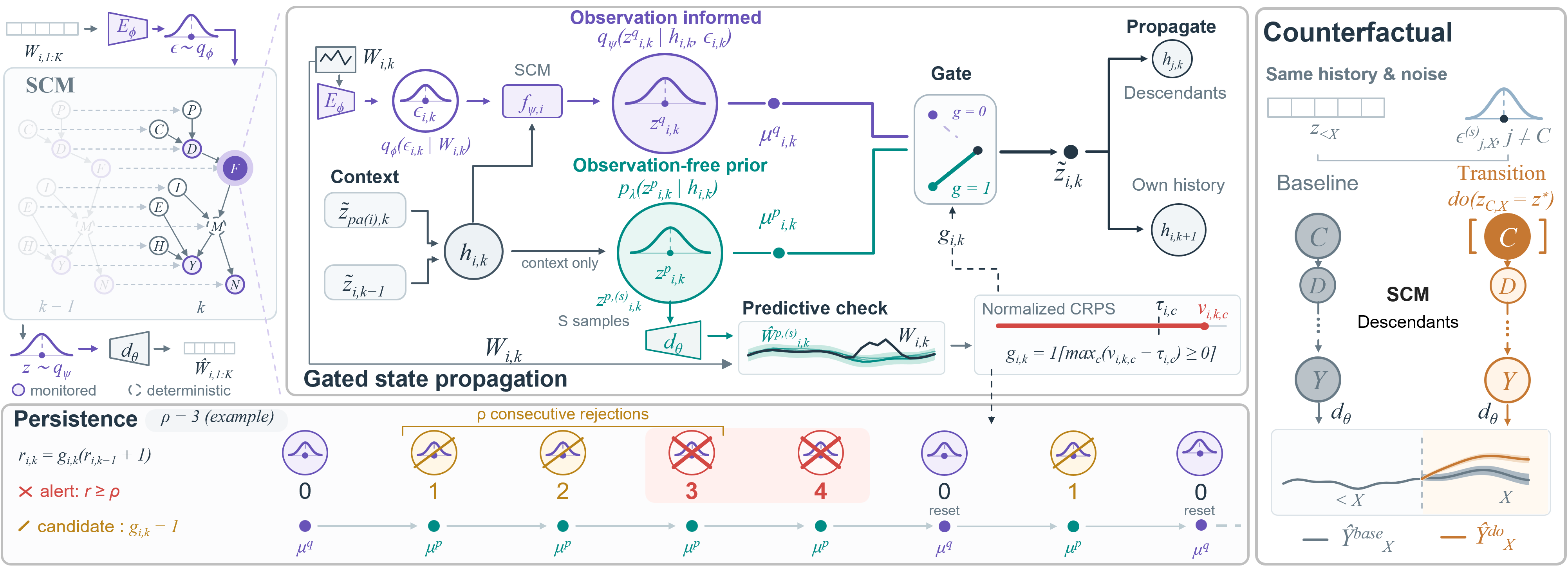}
\caption{\textbf{\model architecture.} Left: Observed data windows $W$ are encoded into
noise variables and mapped through a physics-informed SCM to latent states. 
Center: context-only reconstructions are checked against
ground truth and used for gating. Bottom: alerts
require $\rho$ consecutive rejections. Right: baseline and transition 
trajectories share history and non-intervened noise,
isolating EGT response to a throttle intervention.}
\label{fig:model-architecture}
\end{figure*}

\shortsectionBf{\model}
Measurements in each observed node $i \in \mathcal{O}$ are used to learn
 a latent state $\bm z_{i,k}\in\mathbb R^d$ at window $k$, 
which we interpret as a representation of the node's local operating state.
An encoder infers a local noise encoding $\bm\epsilon_{i,k}\in\mathbb R^d$
from the node's sensor data window, and the SCM combines this encoding 
with causal-temporal context $\bm h_{i,k}$ to construct $\bm z_{i,k}$:
\begin{equation}
\bm h_{i,k}=
\begin{cases}
\{\bm z_{j,0}:j\in\pa(i)\}, & k=0,\\
\left[\{\bm z_{j,k}:j\in\pa(i)\},\bm z_{i,k-1}\right], & k>0,
\end{cases}
\label{eq:context}
\end{equation}
where $\pa(i)$ denotes the parents of node
$i$.
Here $\bm z_{i,k-1}$ carries the node's latent from the
preceding window, providing temporal context and discouraging predictions that
agree with current parents but make implausible temporal jumps.
Thus, each latent state reflects both the current measurement and the
operating state supported by the node's causal parents and temporal history, and together form the model's representation of
system state at window $k$. We define an anomaly as a disagreement between the 
state implied by a node's current data window and that supported by its
causal-temporal context.

Using nominal, clean time series data, we train \model in two complementary
modes. \emph{Full reconstruction} observes every data window and reconstructs
the complete multisensor observations. \emph{Masked reconstruction} removes
the current window of a monitored node $i\in\mathcal T$ from the predictive
path and reconstructs it from context $\bm h_{i,k}$ only.

\shortsectionIt{Node-local encoding}
For each observed node $i \in \mathcal O$, a shared encoder having parameters $\phi$ with a learned node embedding infers
a diagonal Gaussian over a noise encoding
$\bm\epsilon_{i,k}\in\mathbb R^d$ using only that node's current window:
\begin{align}
q_{\phi}(\bm\epsilon_{i,k}\mid W_{i,k})
&=\Normal\!\left(\bm\mu^{\epsilon}_{i,k},
\diag(\bm\sigma^{\epsilon}_{i,k})\right),\nonumber\\
\bm\epsilon_{i,k}
&=\bm\mu^{\epsilon}_{i,k}
+\sqrt{\bm\sigma^{\epsilon}_{i,k}}\odot\bm\eta_{i,k},
\label{eq:epsilon-posterior}
\end{align}
where $\bm\eta_{i,k}\sim\Normal(\bm 0,I)$. The encoder neither reads another node's measurement nor
mixes successive temporal windows.

\shortsectionIt{Affine structural mechanisms}
The noise encoding $\bm\epsilon_{i,k}$ sampled from the node-local encoder
posteriors drives an SCM with structure defined by $\mathcal G$,
transforming local measurement information into parent and history conditioned
latent states $\bm z^{q}_{i,k}$.
Latent states are updated chronologically and in graph topological order, so for each stochastic node, the SCM
combines context $\bm h_{i, k}$ with the noise encoding $\bm\epsilon_{i,k}$ to obtain:
\begin{align}
\bm a_{i,k}&=\operatorname{softplus}(s_{\psi,i}(\bm h_{i,k})),\nonumber\\
\bm z^{q}_{i,k}
  &=
  b_{\psi,i}(\bm h_{i,k})
  +\bm a_{i,k}\odot\bm\epsilon_{i,k}.
\label{eq:scm}
\end{align}
Equation~(\ref{eq:scm}) implements a conditional affine normalizing flow
from the local noise encoding $\bm\epsilon_{i,k}$ to the latent state
$\bm z^q_{i,k}$. For fixed context $\bm h_{i,k}$, the positive scale
$\bm a_{i,k}$ makes this map invertible, with Jacobian
$\diag(\bm a_{i,k})$. Thus, the flow transforms the encoder's local noise
distribution into a latent-state distribution conditioned on causal
parents and temporal history. The shift $b_{\psi,i}$ and raw scale $s_{\psi,i}$ are outputs of a
node-specific neural network, making the mechanism nonlinear in its context
and affine in its noise encoding. Equation~(\ref{eq:scm}) applies to every observed stochastic node, including
roots.  For a root node, $\pa(i)=\varnothing$ so its learned initial affine
mechanism is unconditional, while its learned transition mechanism is
conditioned on the previous root state $\bm z^{q}_{i,k-1}$. 

Together, (\ref{eq:epsilon-posterior}) and \ref{eq:scm} imply that:
\begin{align}
q_{\psi}(\bm z^{q}_{i,k}\mid \bm h_{i,k},\bm \epsilon_{i,k})
&=\Normal\!\left(\bm\mu^q_{i,k},\diag(\bm\sigma^q_{i,k})\right)
,\nonumber\\
\bm\mu^q_{i,k}&=b_{\psi,i}(\bm h_{i,k})
 +\bm a_{i,k}\odot\bm\mu^\epsilon_{i,k},\nonumber\\
\bm\sigma^q_{i,k}&=\bm a_{i,k}^2\odot\bm\sigma^\epsilon_{i,k}.
\label{eq:z-posterior}
\end{align}
For a deterministic node $i\in\mathcal D$, the affine noise-encoding term is absent
and its state is computed as $\bm z_{i,k}=f_{\psi,i}(\bm h_{i,k})$.  Such
nodes have no local encoder posterior, decoder, or KL term.

\newcounter{picvaealgorithm}
\begin{figure}[t]
\centering
\begin{minipage}{\columnwidth}
\scriptsize
\setlength{\algorithmicindent}{0.5em}
\refstepcounter{picvaealgorithm}\label{alg:picvae-pipeline}
\hrule
\vspace{0.5ex}
\textbf{Algorithm~\thepicvaealgorithm. \model: training, validation, and testing}
\vspace{0.5ex}
\hrule
\begin{algorithmic}[1]
\REQUIRE {Train},{Val},{Test} data;
$\mathcal G,\mathcal O,\mathcal D,\mathcal T$;
$\tau_{i,c},\delta_{i,c},S,\rho$ for anomaly detection.
\ENSURE $\Theta$; validation and test predictive metrics.
\STATE Initialize $\Theta$.
\FOR{epoch $e$}
  \FOR{minibatch $\mathcal B\subseteq\mathsf{Train}$}
    \FOR{trajectory $W\in\mathcal B$}
      \FOR{window $W_k\in W$ (chronological)}
        \STATE \textbf{Observation-informed posterior:}
        $\bm\epsilon_{i,k}\sim q_\phi(\bm\epsilon_{i,k}\mid W_{i,k})$,
        $i\in\mathcal O$.
        \STATE $(\bm z^q_k,\bm h_k)\gets
        \operatorname{SCM}_\psi(\bm\epsilon_k;\mathcal G,\bm z^q_{k-1})$ (topological).
        \STATE $\widehat W^q_{i,k}\gets d_\theta(\bm z^q_{i,k})$,
        $i\in\mathcal O$.
        \STATE \textbf{Observation-free prior:}
        $\widehat W^p_{i,k}\gets
        d_\theta(\bm\mu^p_{\lambda,i}(\bm h_{i,k}))$,
        $i\in\mathcal T$, $k>0$.
      \ENDFOR
    \ENDFOR
    \STATE $\mathcal J\gets
    \lambda_{\mathrm{full}}\mathcal J_{\mathrm{full}}
    +\lambda_{\mathrm{mask}}\mathcal J_{\mathrm{mask}}
    +\beta_z\mathcal J_z+\beta_\epsilon\mathcal J_\epsilon$.
    \STATE $\Theta_e\gets
    \operatorname{AdamW}(\Theta_e,\nabla_{\Theta_e}\mathcal J)$.
  \ENDFOR
\ENDFOR
\FOR{$\mathsf A\in\{\mathsf{Val},\mathsf{Test}\}$ ($\Theta$ fixed)}
  \FOR{file sequence $W\in\mathsf A$}
    \STATE $(\widetilde{\bm z}_0,\bm h_0)\gets
    \operatorname{SCM}_\psi(\bm\mu^\epsilon_0;\mathcal G)$;
    $r_{i,0}\gets0$, $i\in\mathcal T$.
    \FOR{window $W_k\in W$, $k>0$ (chronological)}
      \FOR{$i\in\operatorname{Topo}(\mathcal G)$}
        \STATE $\bm h_{i,k}\gets
        [\{\widetilde{\bm z}_{j,k}:j\in\pa(i)\},\widetilde{\bm z}_{i,k-1}]$.
        \IF{$i\in\mathcal D$}
          \STATE $\widetilde{\bm z}_{i,k}\gets f_{\psi,i}(\bm h_{i,k})$.
        \ELSE
          \STATE \textbf{Observation-informed posterior:}
          $\widetilde{\bm z}_{i,k}\gets\bm\mu^q_{i,k}$.
          \IF{$i\in\mathcal T$}
            \STATE \textbf{Observation-free prior:}
            $\bm z^{p,(s)}_{i,k}\sim
            p_\lambda(\bm z^p_{i,k}\mid\bm h_{i,k}),
            \forall s$.
            \STATE $\widehat W^{p,(s)}_{i,k}\gets
            d_\theta(\bm z^{p,(s)}_{i,k})$.
            \STATE $(\widetilde{\bm z}_{i,k},g_{i,k},r_{i,k},a^{(N)}_{i,k})\gets
            \operatorname{Gate}(\bm\mu^q_{i,k},\bm\mu^p_{i,k},
            \{\widehat W^{p,(s)}_{i,k}\}_s,W_{i,k})$
            .
          \ENDIF
        \ENDIF
      \ENDFOR
    \ENDFOR
  \ENDFOR
  \STATE Report metrics.
\ENDFOR
\end{algorithmic}
\hrule
\end{minipage}
\end{figure}

\shortsectionIt{Observation-free prior}
The posterior in (\ref{eq:z-posterior}) is observation-informed because the
current measurement $W_{i, k}$ conditions its noise-encoding posterior $q_{\phi}(\bm\epsilon_{i,k}\mid W_{i,k})$.  For masked reconstruction,
we also learn an observation-free prior that estimates the same latent state
solely from context $\bm h_{i,k}$:
\begin{equation}
p_{\lambda}(\bm z^p_{i,k}\mid \bm h_{i,k})
=\Normal\!\left(
\bm\mu^p_{\lambda,i}(\bm h_{i,k}),
\diag\!\bigl(\bm\sigma^p_{\lambda,i}(\bm h_{i,k})\bigr)
\right).
\label{eq:prior}
\end{equation}
Here, observation-free means that the prior excludes the current target window and its local
noise encoding. It still uses graph-temporal context, including other selected node states and the preceding state of node $i$. During training, a KL term aligns it with the
observation-informed posterior $q_{\psi}(\bm z^q_{i,k}\mid \bm h_{i,k},\bm \epsilon_{i,k})$ on nominal data, encouraging the context-only
distribution to approximate the latent state that would have been obtained
when using $W_{i,k}$.  For masked reconstruction during training and at inference, prior samples are decoded into a
predictive distribution over the withheld window and compared with the
reported measurement $W_{i, k}$ for anomaly scoring.  Thus, the affine SCM forms the
factual state while the observation-free prior provides a
masked prediction and its uncertainty.

\shortsectionIt{Node-local decoding}
A shared decoder with a learned node embedding implements the node-specific map:
\begin{equation}
\widehat W_{i,k}=d_{\theta}(\bm z_{i,k})
\in\mathbb R^{C_i\times L}.
\label{eq:decoder}
\end{equation}
The decoder receives only $\bm z_{i,k}$ and reconstructs the channels assigned
to node $i$.  In full reconstruction, its input follows
$q_{\phi,\psi}(\bm z^q_{i,k}\mid \bm h_{i,k},W_{i,k})$, which uses the current data
window.  In masked reconstruction, its input instead follows
$p_{\lambda}(\bm z^p_{i,k}\mid \bm h_{i,k})$, which excludes the current target window.
Thus, cross-node information reaches $\widehat W_{i,k}$ only through the latent
state. The decoder is deterministic and introduces no additional
randomness. Any predictive variation
in observation space is inherited from latent samples produced upstream.  Nodes in $\mathcal D$
have no decoder because they have no associated data.

\shortsectionBf{Training Objective}
The model is trained using:
\begin{equation}
\mathcal{J}=
\lambda_{\mathrm{full}}\mathcal{J}_{\mathrm{full}}
+\lambda_{\mathrm{mask}}\mathcal{J}_{\mathrm{mask}}
+\beta_z\mathcal{J}_{z}
+\beta_{\epsilon}\mathcal{J}_{\epsilon},
\label{eq:training-objective}
\end{equation}
The reconstruction terms are:
\begin{equation}
\mathcal{J}_{\mathrm{full}}=\operatorname{MSE}(\widehat W^{q},W),\quad
\mathcal{J}_{\mathrm{mask}}=\operatorname{MSE}(\widehat W^{p}_{\mathcal T},W_{\mathcal T}).
\label{eq:reconstruction-losses}
\end{equation}
Here $\widehat W^{q}$ is decoded from the observation-informed states produced
by the affine SCM, whereas $\widehat W^{p}_{\mathcal T}$ is decoded from the
predictive-prior means of the monitored nodes.  Each masked target is trained
independently using observation-informed parent states and history, without
using other targets' predictions as context.  At predictive evaluation, latent
samples from the prior provide the distribution of reconstructed windows.
The KL-divergence terms are:
\begin{align}
\mathcal{J}_{z}
&=\mathbb{E}_{i,k}
\KL\!\left[q_{\psi}
(\bm z^q_{i,k}\mid \bm h_{i,k},\bm \epsilon_{i,k})\,\|\,
p_{\lambda}(\bm z^p_{i,k}\mid \bm h_{i,k})\right],\nonumber\\
\mathcal{J}_{\epsilon}
&=\mathbb{E}_{i,k}
\KL\!\left[q_{\phi}(\bm\epsilon_{i,k}\mid W_{i,k})\,\|\,
\Normal(\bm 0,I)\right].
\label{eq:kl-losses}
\end{align}
$\mathcal{J}_z$ aligns $q_{\psi}
(\bm z_{i,k}\mid \bm h_{i,k},\bm \epsilon_{i,k})$ and
$p_{\lambda}(\bm z_{i,k}\mid \bm h_{i,k})$, while $\mathcal{J}_\epsilon$ regularizes $q_{\phi}(\bm\epsilon_{i,k}\mid W_{i,k})$
toward a standard normal.

\begin{figure}[t]
\centering
\begin{tikzpicture}[
    x=1.4cm,
    observed/.style={circle,draw,minimum size=5.5mm,inner sep=1pt,
        font=\scriptsize},
    target/.style={observed,fill=blue!12,very thick},
    deterministic/.style={observed,dashed,fill=gray!12},
    causal/.style={-{Latex[length=1.5mm]},semithick}
]
    \node[observed] (C) at (0,0) {$C$};
    \node[target] (D) at (1.1,0) {$D$};
    \node[target] (F) at (2.2,0) {$F$};
    \node[deterministic] (M) at (3.3,0) {$M$};
    \node[target] (Y) at (4.4,1.05) {$Y$};
    \node[target] (N) at (4.4,0) {$N$};

    \node[observed] (P) at (1.1,1.05) {$P$};
    \node[observed] (I) at (2.2,1.05) {$I$};
    \node[observed] (H) at (3.3,1.05) {$H$};
    \node[observed] (E) at (5.5,1.05) {$E$};

    \draw[causal] (C) -- (D);
    \draw[causal] (P) -- (D);
    \draw[causal] (D) -- (F);
    \draw[causal] (F) -- (M);
    \draw[causal] (I) -- (M);
    \draw[causal] (M) -- (Y);
    \draw[causal] (M) -- (N);
    \draw[causal] (H) -- (Y);
    \draw[causal] (E) -- (Y);
\end{tikzpicture}
\caption{Physics-informed engine causal graph matching Table~\ref{tab:graph}.
\textcolor{Orchid}{Blue} nodes $D,F,Y,N$ are monitored targets; dashed node $M$ is the
deterministic latent combustion mediator. Temporal self-dependencies are omitted for brevity.}
\label{fig:engine-graph}
\end{figure}
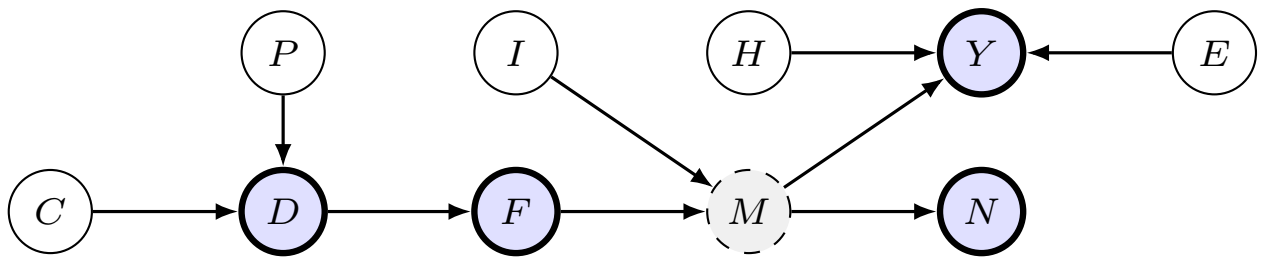

\shortsectionBf{Gated State Propagation}
At inference, nodes are processed chronologically and in graph topological order. When node $i$ is reached, its context
${\bm h}_{i,k}$ is formed from the states already selected for its
current parents and its own selected state from the preceding window. So, a
node's gate decision affects its descendants immediately as well as
its own state in the future.

\begin{table}[t]
\caption{Physics-informed engine graph variables.}
\label{tab:graph}
\centering
\scriptsize
\setlength{\tabcolsep}{3.1pt}
\begin{tabular*}{\columnwidth}{@{\extracolsep{\fill}}c>{\raggedright\arraybackslash}p{0.24\columnwidth}c>{\raggedright\arraybackslash}p{0.45\columnwidth}@{}}
\toprule
Node & Variable & Unit & Meaning \\
\midrule
$C$ & Throttle & \% & Engine throttle setting. \\
$I$ & Intake temp. & ${}^{\circ}\mathrm{C}$ & Temp. of air entering the engine. \\
$N$ & Engine speed & rpm & Engine rotational speed. \\
$P$ & Fuel pressure & psi & Pressure in the fuel-supply line. \\
$D$ & Injection duration & $\mu\mathrm{s}$ & Fuel-injector opening time. \\
$F$ & Fuel rate & $\mathrm{dL}\,\mathrm{h}^{-1}$ & Volumetric fuel consumption rate. \\
$H$ & Cylinder-head temp. & ${}^{\circ}\mathrm{C}$ & Temp. of the engine cylinder head. \\
$E$ & Environment & ${}^{\circ}\mathrm{C},\,\%$ & Air temp. and relative humidity. \\
$Y$ & Exhaust-gas temp. & ${}^{\circ}\mathrm{C}$ & Temp. of the engine exhaust gases. \\
$M$ & Combustion mediator & -- & Learned deterministic latent state. \\
\bottomrule
\end{tabular*}
\end{table}

\begin{figure}[b]
\centering
\begin{minipage}{\columnwidth}
\scriptsize
\setlength{\algorithmicindent}{0.5em}
\refstepcounter{picvaealgorithm}\label{alg:picvae-gating}
\hrule
\vspace{0.5ex}
\textbf{Algorithm~\thepicvaealgorithm. $\operatorname{Gate}$: \model node-wise gating and persistence}
\vspace{0.5ex}
\hrule
\begin{algorithmic}[1]
\REQUIRE \textbf{Observation-informed posterior:} $\bm\mu^q_{i,k}$;
\textbf{Observation-free prior:} $\bm\mu^p_{i,k}$;
\textbf{Predicted windows:} $\{\widehat W^{p,(s)}_{i,k}\}_{s=1}^S$;
\textbf{Observed target window:} $W_{i,k}$, Trained $(\phi,\psi,\theta, \lambda)$; 
$\mathcal G,\mathcal O,\mathcal D,S$; Test data
\ENSURE $\widetilde{\bm z}_{i,k},g_{i,k},r_{i,k},a^{(N)}_{i,k}$.
\STATE $x_{i,k,c,\ell}\gets[W_{i,k}]_{c,\ell}$;
$\widehat x^{p,(s)}_{i,k,c,\ell}\gets
[\widehat W^{p,(s)}_{i,k}]_{c,\ell}$.
\STATE $c_{i,k,c,\ell}\gets\operatorname{CRPS}
(\{\widehat x^{p,(s)}_{i,k,c,\ell}\}_{s=1}^S,x_{i,k,c,\ell})$;
$s^p_{i,k,c,\ell}\gets\operatorname{Std}_s
(\widehat x^{p,(s)}_{i,k,c,\ell})$.
\STATE $v_{i,k,c}\gets\operatorname{median}_{\ell\in\mathcal L_k}
\dfrac{c_{i,k,c,\ell}}{\max(s^p_{i,k,c,\ell},\delta_{i,c})}$,
$c=1,\ldots,C_i$.
\IF{$\max_{1\leq c\leq C_i}\{v_{i,k,c}-\tau_{i,c}\}\geq0$}
  \STATE $\widetilde{\bm z}_{i,k}\gets\bm\mu^p_{i,k}$;
  $g_{i,k}\gets1$.
\ELSE
  \STATE $\widetilde{\bm z}_{i,k}\gets\bm\mu^q_{i,k}$;
  $g_{i,k}\gets0$.
\ENDIF
\STATE \textbf{Persistence:}
$r_{i,k}\gets g_{i,k}(r_{i,k-1}+1)$;
$a^{(N)}_{i,k}\gets\mathbf 1[r_{i,k}\geq\rho]$.
\RETURN $(\widetilde{\bm z}_{i,k},g_{i,k},r_{i,k},a^{(N)}_{i,k})$.
\end{algorithmic}
\hrule
\end{minipage}
\end{figure}

For each monitored node, we construct two point-state candidates from $\bm h_{i,k}$. The measurement-informed candidate applies the affine SCM
to the noise encoding $\bm \epsilon_{i,k}$ of the arriving local window, whereas the
context-only candidate is calculated from the observation-free prior:
\begin{align}
\bm\mu^q_{i,k}
  &=\mathbb E_{q_{\psi}(\bm z_{i,k}\mid
     {\bm h}_{i,k},\bm \epsilon_{i,k})}[\bm z_{i,k}],\nonumber\\
\bm\mu^p_{i,k}
  &=\mathbb E_{p_{\lambda}(\bm z_{i,k}\mid{\bm h}_{i,k})}
    [\bm z_{i,k}].
\label{eq:test-candidates}
\end{align}
We draw and decode $S$ samples from $p_{\lambda}(\bm z_{i,k}\mid{\bm h}_{i,k})$:
\begin{equation}
\bm z^{p,(s)}_{i,k}\sim
p_\lambda(\bm z_{i,k}\mid{\bm h}_{i,k}),\qquad
\widehat W^{p,(s)}_{i,k}=d_\theta(\bm z^{p,(s)}_{i,k}).
\label{eq:predictive-samples}
\end{equation}
For channel $c$ and within-window index $\ell$, let $x_{i,k,c,\ell}$ and
$\widehat x^{p,(s)}_{i,k,c,\ell}$ denote the observed and predicted scalars. The empirical continuous ranked probability score
(CRPS)~\cite{gneiting2007scoring} is
\begin{equation}
\begin{aligned}
c_{i,k,c,\ell}
&=\frac{1}{S}\sum_{s=1}^{S}
\left|\widehat x^{p,(s)}_{i,k,c,\ell}-x_{i,k,c,\ell}\right|\\
&\quad-\frac{1}{2S^2}\sum_{s=1}^{S}\sum_{m=1}^{S}
\left|\widehat x^{p,(s)}_{i,k,c,\ell}
-\widehat x^{p,(m)}_{i,k,c,\ell}\right|.
\end{aligned}
\label{eq:crps}
\end{equation}
Let $s^p_{i,k,c,\ell}$ denote the predictive standard deviation across the
$S$ decoded values at the same node, window, channel, and time index. We
normalize CRPS by this scale and take the median over newly arrived indices $\mathcal L_k$:
\begin{equation}
v_{i,k,c}=\operatorname{median}_{\ell\in\mathcal L_k}
\frac{c_{i,k,c,\ell}}{s^p_{i,k,c,\ell}}.
\label{eq:window-score}
\end{equation}
Here $\mathcal L_k$ is the whole window for nonoverlapping windows and only
the new tail otherwise. This yields one dimensionless score per channel
and window. For each channel, $\tau_{i,c}$ is the $\alpha$th percentile of the threshold scores  calculated with (\ref{eq:window-score}), calibrated using nominal validation data. Validation calibration is teacher-forced, so each
target is scored independently using observation-informed posterior-mean
parents and the observation-informed posterior-mean state of the same node
from the preceding window. No gate decision or context-only replacement is
propagated through the validation trajectory and thresholds remain fixed during
inference.
During inference, the gate turns on when any channel score reaches $\tau_{i,c}$:
\begin{align}
g_{i,k}&=\mathbf{1}\!\left[
\max_{1\leq c\leq C_i}\{v_{i,k,c}-\tau_{i,c}\}\geq0
\right],\nonumber\\
\widetilde{\bm z}_{i,k}
&=(1-g_{i,k})\bm\mu^q_{i,k}+g_{i,k}\bm\mu^p_{i,k}.
\label{eq:gate-selection}
\end{align}

The gate therefore controls state propagation: the observation-free predictive distribution is produced and compared with the
observed data for every node $i \in \mathcal{T}$. If the data is accepted,  $\bm\mu^q_{i,k}$ is created with the data and then propagated, else $\bm\mu^p_{i,k}$ is propagated as is. This selected point
state immediately supplies context to descendants and history for the next
window. Prior samples $\bm z^{p,(s)}_{i,k}$ are used only to represent local predictive uncertainty
and are never propagated. Unmonitored observed nodes always
propagate their measurement-informed state, while deterministic nodes are
recomputed from the states selected for their parents and do not undergo gating.

\shortsectionBf{Alert Persistence}
Persistence is applied to every gate decision during inference.  For monitored node
$i$ at window $k$,
\begin{equation}
r_{i,k}=g_{i,k}\times(r_{i,k-1}+1),\quad
a^{(N)}_{i,k}=\mathbf{1}[r_{i,k}\geq \rho].
\label{eq:persistence}
\end{equation}
Here $r_{i,k}$ is the number of consecutive gated windows and $\rho$ is the
persistence threshold.  A window with all channel scores below their thresholds resets this count to $0$.  Thus, a threshold crossing replaces
the selected latent state immediately, but a final anomaly alert requires
$\rho$ consecutive rejected windows.

\shortsectionBf{Model-Based Counterfactuals}
\label{subsec:model-based-counterfactuals}
Counterfactual prediction follows the abduction-action-prediction procedure
under the assumed SCM~\cite{pearl2009}, with the goal of intervening
on $C$ and observing its effect on $Y$. Given a baseline trajectory of $X$
consecutive, length-$L$ windows, we draw $S$ samples
$\bm\epsilon^{(s)}_{i,k}$ from
$q_{\phi}(\bm\epsilon_{i,k}\mid W_{i,k})$ for each window
$k\in\{1,\dots,X\}$ for every node $i \in \mathcal{O}$. Mapping each draw through (\ref{eq:scm}) and decoding its
final $Y$ state produces a baseline EGT sample
$\widehat Y^{\mathrm{base},(s)}_{X,\ell}$. Thus,
$\{\widehat Y^{\mathrm{base},(s)}_{X,\ell}\}_{s=1}^{S}$ forms the baseline
EGT distribution at each final-window sample $\ell$. We also construct a reference baseline history $\bm z_{i,k}$ by propagating the
encoder means $\bm\mu^\epsilon_{i,k}$ through the SCM, supplying it as
the common context for a single intervention that is held fixed
across all $S$ posterior draws.

An alternative final-window throttle measurement $W^{\mathrm{do}}_{C,X}$ is
used only to construct the action. Its encoder output mean
$\bm\mu^{\mathrm{do},\epsilon}_{C,X}$ from (\ref{eq:epsilon-posterior}) is passed through its learned SCM
mechanism in (\ref{eq:scm}) using the reference context
$\bm h_{C,X}=\bm z_{C,X-1}$, producing
\begin{equation}
\bm z^{\mathrm{do}}_{C,X}
=b_{\psi,C}(\bm h_{C,X})
+\bm a_{C,X}\odot\bm\mu^{\mathrm{do},\epsilon}_{C,X},
\label{eq:counterfactual-action}
\end{equation}
which is clamped at the throttle node for all $S$ draws. For every
non-intervened observed node $i$, we retain the same
abducted $\bm\epsilon^{(s)}_{i,X}$ used in its baseline trajectory and
recompute the final-window states in graph topological order, while deterministic
nodes are recomputed using $f_{\psi,i}(\bm h_{i,X})$. States before index $X$
remain unchanged, and at index $X$, only node $C$ and its descendants
can change. Decoding the resulting $Y$ state gives
$\widehat Y^{\mathrm{do},(s)}_{X,\ell}$, so
$\{\widehat Y^{\mathrm{do},(s)}_{X,\ell}\}_{s=1}^{S}$ forms a second EGT
distribution under the intervention. The two EGT distributions are paired:
samples having the same $s$ share the same abducted innovations at every
non-intervened node. The baseline EGT distribution varies with all sampled
innovations, whereas the intervention EGT distribution retains variation from
the non-intervened nodes while the throttle action remains fixed.

\begin{figure}[t]
\centering
\begin{minipage}{\columnwidth}
\scriptsize
\setlength{\algorithmicindent}{0.5em}
\refstepcounter{picvaealgorithm}\label{alg:picvae-counterfactual}
\hrule
\vspace{0.5ex}
\textbf{Algorithm~\thepicvaealgorithm. \model: model-based counterfactual generation}
\vspace{0.5ex}
\hrule
\begin{algorithmic}[1]
\REQUIRE Baseline $W=(W_k)_{k=1}^{X}$;
action window $W^{\mathrm{do}}_{C,X}$; Trained $(\phi,\psi,\theta)$; $\mathcal G,\mathcal O,\mathcal D,S$; Test data
\ENSURE $\{\widehat Y^{\mathrm{base},(s)}_{X,\ell}\}_{s=1}^{S}$,
$\{\widehat Y^{\mathrm{do},(s)}_{X,\ell}\}_{s=1}^{S}$,
$\ell=1,\ldots,L$.
\STATE \textbf{Posterior path:}
$q_\phi\rightarrow\operatorname{SCM}_\psi\rightarrow d_\theta$
($p_\lambda$ unused throughout).
\STATE $\bm z_0\gets\varnothing$;
$\bm z^{\mathrm{base},(s)}_0\gets\varnothing$, $s=1,\ldots,S$.
\FOR{window $W_k\in W$ (chronological)}
  \STATE \textbf{Abduction:} obtain
  $q_\phi(\bm\epsilon_{i,k}\mid W_{i,k})$ from
  (\ref{eq:epsilon-posterior}), $i\in\mathcal O$.
  \STATE $\bm\mu^\epsilon_k\gets(\bm\mu^\epsilon_{i,k})_{i\in\mathcal O}$.
  \STATE $\bm\epsilon^{(s)}_{i,k}\sim
  q_\phi(\bm\epsilon_{i,k}\mid W_{i,k})$,
  $i\in\mathcal O$, $s=1,\ldots,S$.
  \STATE \textbf{Sampled baseline:}
  $(\bm z^{\mathrm{base},(s)}_k,\bm h^{\mathrm{base},(s)}_k)
  \gets\operatorname{SCM}_\psi
  (\bm\epsilon^{(s)}_k;\mathcal G,\bm z^{\mathrm{base},(s)}_{k-1})$
  (topological).
  \STATE \textbf{Reference history:}
  $(\bm z_k,\bm h_k)\gets
  \operatorname{SCM}_\psi(\bm\mu^\epsilon_k;\mathcal G,\bm z_{k-1})$.
\ENDFOR
\STATE $\widehat Y^{\mathrm{base},(s)}_{X,\ell}\gets
[d_\theta(\bm z^{\mathrm{base},(s)}_{Y,X})]_{1,\ell}$,
$s=1,\ldots,S$, $\ell=1,\ldots,L$.
\STATE \textbf{Action:}
$\bm\mu^{\mathrm{do},\epsilon}_{C,X}\gets
\mathbb E_{q_\phi(\bm\epsilon_{C,X}\mid W^{\mathrm{do}}_{C,X})}
[\bm\epsilon_{C,X}]$.
\STATE $\bm h_{C,X}\gets\bm z_{C,X-1}$.
\STATE $\bm z^{\mathrm{do}}_{C,X}\gets
b_{\psi,C}(\bm h_{C,X})
+\bm a_{C,X}\odot\bm\mu^{\mathrm{do},\epsilon}_{C,X}$.
\FOR{$s=1,\ldots,S$}
  \STATE \textbf{Prediction:}
  $\bm z^{\mathrm{do},(s)}_k\gets\bm z^{\mathrm{base},(s)}_k$,
  $k<X$.
  \FOR{$i\in\operatorname{Topo}(\mathcal G)$}
    \STATE $\bm h^{\mathrm{do},(s)}_{i,X}\gets
    [\{\bm z^{\mathrm{do},(s)}_{j,X}:j\in\pa(i)\},
    \bm z^{\mathrm{base},(s)}_{i,X-1}]$.
    \IF{$i=C$}
      \STATE $\bm z^{\mathrm{do},(s)}_{C,X}\gets\bm z^{\mathrm{do}}_{C,X}$.
    \ELSIF{$i\in\mathcal O$}
      \STATE $\bm z^{\mathrm{do},(s)}_{i,X}\gets
      \operatorname{SCM}_{\psi,i}\bigl(\bm\epsilon^{(s)}_{i,X};
      \mathcal G,\bm z^{\mathrm{do},(s)}_X,
      \bm z^{\mathrm{base},(s)}_{i,X-1}\bigr)$.
    \ELSE
      \STATE $\bm z^{\mathrm{do},(s)}_{i,X}\gets
      f_{\psi,i}(\bm h^{\mathrm{do},(s)}_{i,X})$.
    \ENDIF
  \ENDFOR
  \STATE $\widehat Y^{\mathrm{do},(s)}_{X,\ell}\gets
  [d_\theta(\bm z^{\mathrm{do},(s)}_{Y,X})]_{1,\ell}$,
  $\ell=1,\ldots,L$.
\ENDFOR
\RETURN $\{\widehat Y^{\mathrm{base},(s)}_{X,\ell}\}_{s=1}^{S}$,
$\{\widehat Y^{\mathrm{do},(s)}_{X,\ell}\}_{s=1}^{S}$.
\end{algorithmic}
\hrule
\end{minipage}
\end{figure}

\section{Experiments}

Our evaluation of \model addresses five research questions:
\noindent\textbf{RQ1:} How does the physics-informed graph structure affect
reconstruction of the system state under nominal operating conditions?
\noindent\textbf{RQ2:} How effectively does \model detect simulated anomalies?
\noindent\textbf{RQ3:} Do model-based exogeneous root-node interventions produce outcome-state responses that agree in direction and magnitude with observed transition contrasts?
\noindent\textbf{RQ4:} How does gating affect anomaly detection and subsequent recovery?
\noindent\textbf{RQ5:} How well does \model generalize across datasets and
causal graphs from different application domains?

\shortsectionBf{Physics-Informed Graph Configuration}
We use a reduced-order physics-informed engine graph with temporal self-dependencies as summarized in
Table~\ref{tab:graph} and Fig.~\ref{fig:engine-graph}. We construct the
graph from a component-based mean-value engine model (MVEM) of the pathways
influencing exhaust gas temperature (EGT), following Eriksson and
Nielsen~\cite{ErikssonNielsen2014MVEM}. The subsystem physics equations describe flow
restrictions, throttle flow, cylinder mass flow, intake volumes, fuel delivery,
air-fuel ratio, and engine-out temperature. For the EGT subsystem, we
use Eriksson's lumped exhaust heat-transfer models to establish the relevant
physical dependencies~\cite{Eriksson2002ExhaustTemperature}.
These equations inform graph structure rather than prescribing the learned
mechanisms. Instead of identifying symbolic governing equations, we use neural
SCM mechanisms to approximate nonlinear relationships among the learned
latent states.

\shortsectionBf{Data and Preprocessing}
We evaluate \model using data collected at $0.5$Hz from a heavy-lift drone,
partitioning log files into disjoint training, validation, and test
sets. For each log, we extract data from sensors listed in
Table~\ref{tab:graph}, sort measurements chronologically, remove duplicate
timestamps, and handle invalid or missing
values consistently. We then resample all channels onto a common time grid and normalize
them using training-set statistics. The resulting signals are divided into
windows $W_{i,k}$ and grouped into fixed-length sequences of consecutive windows which we refer to as \emph{trajectories}.

\shortsectionBf{Training and Inference Procedure}
Training uses trajectories of $X$ consecutive, $L$-length windows from individual log files. We first train for full reconstruction, then introduce KL regularization and
masked prediction. In the final stage, we refine only the monitored transition
priors using masked reconstruction and state KL alignment to the fixed
posterior; the encoder, affine SCM, and decoder remain frozen. This stage
brings training closer to inference by optimizing context-only predictions
that exclude the current target measurement from their inputs. Both VAE variants were optimized using AdamW with a learning rate of $5\times10^{-4}$. Validation and inference retain the training window length $L$ and stride,
but extend the latent-state recursion across the entire file. Nominal predictive evaluation propagates observation-informed posterior-mean
states, whereas anomaly-detection inference propagates gate-selected states.
The selected configurations and computing environment are detailed in
Appendix~\ref{app:implementation}.

\shortsectionBf{Experimental Design}
\label{subsec:experimental-design}

\shortsectionIt{RQ1: Graph importance}
RQ1 examines whether the physics-informed dependencies in $\mathcal G$
improve reconstruction of nominal operating states beyond the information
available from temporal history alone. We evaluate \model using masked
reconstruction: the current data window of a monitored node is withheld
from the predictive path and reconstructed from the current states of its
causal parents and its own latent state from the preceding window. As a probabilistic baseline, we train a temporal-only counterpart on
$\mathcal G_{\mathrm{temp}}$, which retains every temporal self-dependency
but removes all contemporaneous edges. Each node must therefore predict its
current data window using only its own latent history. The two models
share the node-local encoder and decoder design, latent dimensions, and
training procedure. Thus, the comparison assesses the contribution of contemporaneous parent information
alongside temporal dependence.

For comparison with existing works, we also use a pretrained Moirai 1.1-R, fine-tuned jointly across monitored physical 
sensors. Like \model, it assumes current parent measurements are available and reliable.
Since Moirai has no explicit structural equations or recurrently updated causal latent states,
each task only receives one preceding target/context
window and current parent windows as context, with the current target masked.
Patch size is fixed to the number of samples per window, giving one patch
per window per channel.
We use the same data splits and train-only normalization, and select checkpoints
by validation standardized CRPS.

\shortsectionIt{RQ2: Simulated anomaly detection}
RQ2 evaluates whether \model can detect sustained anomalies while
avoiding false alerts during nominal operation. We create corrupted versions
of the test logs by perturbing one monitored node $i\in\mathcal T$
at a time, leaving all other recorded data channels unchanged. For each
log, we randomly place five non-overlapping anomaly \emph{episodes},
each lasting $2$-$15$ consecutive windows. The first window is left
uncorrupted to initialize the latent state.

We evaluate $4$ perturbations in separate versions of each log: zero
replacement, additive zero-mean Gaussian noise with standard deviation
$3\sigma$, and constant biases of $+2\sigma$ and $-2\sigma$. These represent
loss of signal, increased measurement noise, and sustained measurement offsets,
respectively. Here, $\sigma$ is estimated separately for each data channel and the episode-start operating regime using nominal validation data. Each log is evaluated chronologically using the trained \model and
validation-calibrated gate thresholds. Gating and latent-state propagation
remain active throughout the stream so earlier gate decisions can affect
later predictions. We repeat the experiment over $10$ random seeds, sampling a new anomaly schedule for each seed while reusing
the same injected anomaly episode locations and durations across monitored nodes and
perturbation types for each log in that seed. The original uncorrupted logs
provide clean controls for evaluating false alerts.

\shortsectionIt{RQ3: Counterfactual capability}
We examine whether changing the throttle input at node $C$ produces an
EGT response at node $Y$ that agrees with observed system behavior. Towards this end, we
construct transition-baseline pairs from held-out test logs, identifying and pairing similar
 trajectories by a throttle change in the final window. Each transition trajectory is paired with a baseline trajectory from the
same log. The baseline has a similar multivariate history over the first
$X-1$ windows, but no throttle change in the final window. This pairing
provides a comparison between trajectories with similar preceding system
behavior and different final-window throttle inputs.

For each pair, the transition trajectory's final throttle window supplies
$W^{\mathrm{do}}_{C,X}$. We apply this action to the matched baseline using
Algorithm~\ref{alg:picvae-counterfactual}, retaining its preceding history
and the abducted innovations at non-intervened nodes. We compare the
predicted EGT effect with the observed baseline response
contrast, assessing agreement in both direction and magnitude. Because the pairs come from
observational logs rather than controlled interventions, the experiment
evaluates model-based counterfactual agreement under the assumed graph
$\mathcal G$ but it does not identify the unobserved physical counterfactual.

\shortsectionIt{RQ4: Gating ablation}
We examine how the selection of propagated latent states affects anomaly
detection. We evaluate \model as in RQ2 under
three inference policies, changing only the state-selection rule at monitored
nodes. \emph{No gate} always propagates the observation-informed posterior
mean $\bm\mu^q_{i,k}$. \emph{Gate} uses the CRPS rule in
(\ref{eq:gate-selection}) to select between $\bm\mu^q_{i,k}$ and the
observation-free prior mean $\bm\mu^p_{i,k}$.
\emph{Oracle gate} propagates $\bm\mu^p_{i,k}$ exactly when the injected
corruption modifies that node's measurement window, and $\bm\mu^q_{i,k}$
otherwise. Oracle labels determine state selection; alerts still follow CRPS and persistence. All policies reuse the same four perturbation types, episode
schedules, corruption realizations, clean controls, and the
nominal validation thresholds.

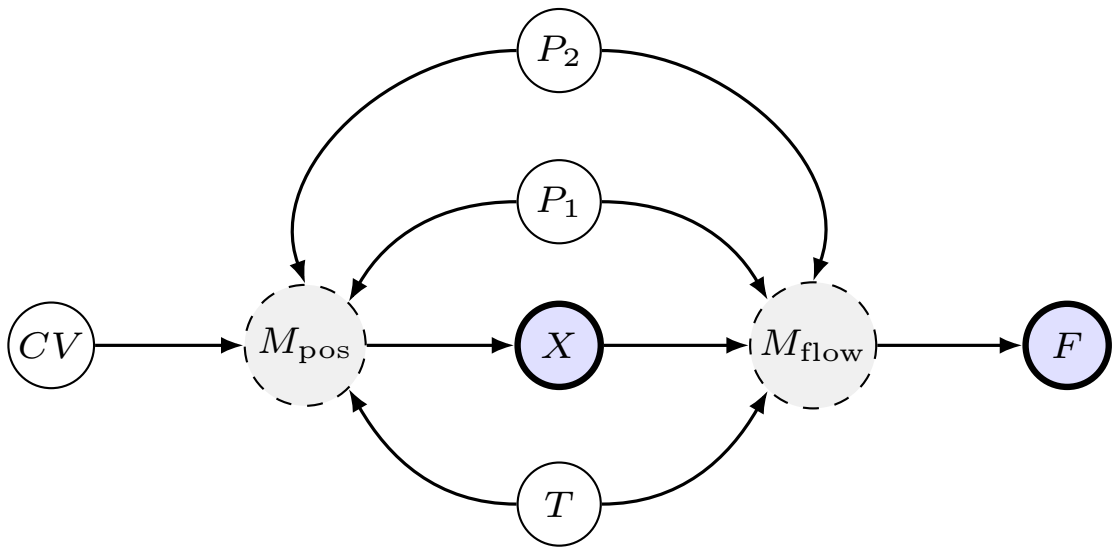
\begin{figure}[b]
\centering
\begin{tikzpicture}[
    x=1.4cm,
    observed/.style={circle,draw,minimum size=5.5mm,inner sep=1pt,
        font=\scriptsize},
    target/.style={observed,fill=blue!12,very thick},
    deterministic/.style={observed,dashed,fill=gray!12,minimum size=8mm},
    causal/.style={-{Latex[length=1.5mm]},semithick}
]
    \node[observed] (CV) at (0,0) {$CV$};
    \node[deterministic] (Mpos) at (1.2,0) {$M_{\mathrm{pos}}$};
    \node[target] (X) at (2.4,0) {$X$};
    \node[deterministic] (Mflow) at (3.6,0) {$M_{\mathrm{flow}}$};
    \node[target] (F) at (4.8,0) {$F$};
    \node[observed] (P1) at (2.4,0.95) {$P_1$};
    \node[observed] (P2) at (2.4,1.95) {$P_2$};
    \node[observed] (T) at (2.4,-1.05) {$T$};

    \draw[causal] (CV) -- (Mpos);
    \draw[causal] (Mpos) -- (X);
    \draw[causal] (X) -- (Mflow);
    \draw[causal] (Mflow) -- (F);
    \draw[causal] (P1.west) to[out=180,in=60] (Mpos.north east);
    \draw[causal] (P1.east) to[out=0,in=120] (Mflow.north west);
    \draw[causal] (P2.west) to[out=180,in=110] (Mpos.north);
    \draw[causal] (P2.east) to[out=0,in=70] (Mflow.north);
    \draw[causal] (T.west) to[out=180,in=-60] (Mpos.south east);
    \draw[causal] (T.east) to[out=0,in=-120] (Mflow.south west);
\end{tikzpicture}
\caption{Reduced physics-informed DAMADICS actuator graph used in RQ5.
\textcolor{blue}{Blue} nodes $X,F$ are monitored targets; dashed nodes
$M_{\mathrm{pos}},M_{\mathrm{flow}}$ are deterministic latent mediators for
positioning and valve flow. All other nodes are observed. Temporal self-dependencies at every
node are omitted for clarity.}
\label{fig:damadics-graph}
\end{figure}

\shortsectionIt{RQ5: Generalization capability}
We examine the applicability of \model to a different physical system
using actuator 1 of the DAMADICS benchmark~\cite{bartys2006damadics}.
We retain the entire architecture and training objective, instantiate a reduced actuator graph, and
learn new parameters from DAMADICS data. The six observed nodes
represent controller command $CV$, inlet and outlet pressures $P_1,P_2$,
fluid temperature $T$, rod displacement $X$, and flow $F$ as shown in Figure~\ref{fig:damadics-graph}. We monitor $\mathcal T=\{X,F\}$ and retain temporal self-dependencies.

\begin{figure*}[t]
  \centering
  \includegraphics[width=0.9\textwidth]{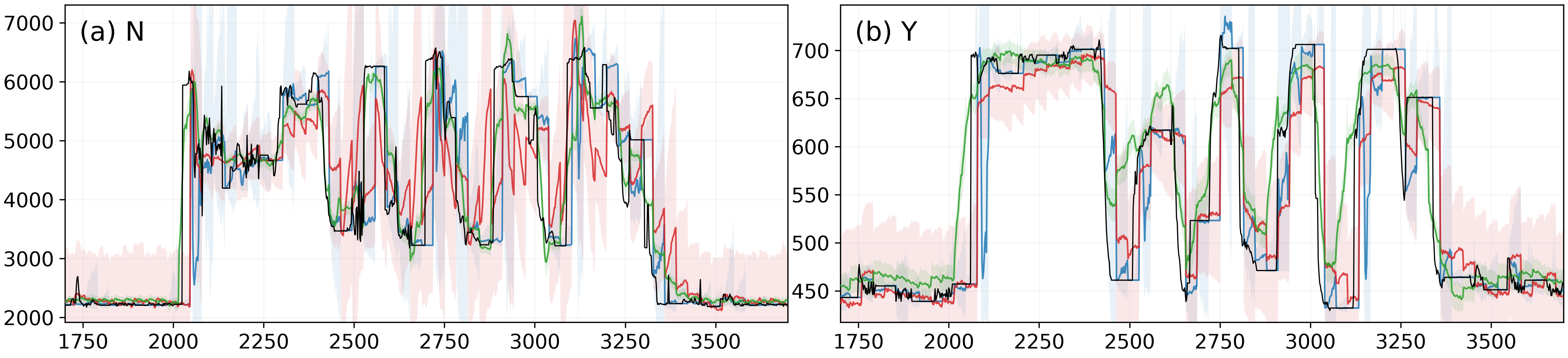}
  \caption{Example masked reconstructions from \model and its temporal-only counterpart over 2000 seconds of one held-out test trajectory. Black denotes the observed signal,
  \textcolor{Green}{green} denotes the median by \model, \textcolor{Red}{red} denotes the median by the temporal-only model, \textcolor{blue}{Blue} denotes the median by Moirai-small, and the bands are their respective $90\%$ intervals. Intervals extending beyond the displayed vertical ranges are clipped.}
  \label{fig:rq1-r30-reconstruction}
\end{figure*}

Of the $25$ daily recordings sampled at $1$Hz, the $21$ days without scheduled fault
injections are partitioned into $15$ training, $3$ validation, and $3$
nominal test days, and reserve the anomaly recordings for
fault evaluation. Splits are disjoint at the file level, and normalization
uses training data only. Of the $4$ fault recordings, we exclude November 9 after observing numerical instability
in preliminary rollouts. The remaining three fault recordings are used for evaluation on real-world anomalous data.
We refer the reader to the DAMADICS benchmark documentation for details on the fault types~\cite{bartys2006damadics}.

\shortsectionIt{Additional sensitivity experiments}
To measure how sensitive the model is to certain hyperparameter choices, we perform two additional experiments on the
heavy-lift drone dataset: \newline \textbf{1.} We vary the sampling rate over $2$, $1$, $0.5$, $0.25$,
and $0.125\,\mathrm{Hz}$ while retaining the latent size $d = 8$ and window length and stride $32$s. Alongside this,
 we use the same sampling rates with latent dimensions $d=32,16,8,4,2$, respectively, maintaining a constant sample-to-latent ratio $L/d=2$.
\textbf{2.} We vary window size $L$ and stride over $8$, $16$, $32$, $64$, and $128\,\mathrm{s}$ at $0.5\,\mathrm{Hz}$, keeping latent size $d=8$ fixed. 
In addition, we vary latent size $d$ over $2$, $4$, $8$, $16$, and $32$ over those respective window sizes at $0.5\,\mathrm{Hz}$, keeping a constant sample-to-latent ratio $L/d=2$.
 All other hyperparameters pertaining to the \model model selected for reporting in the RQs are retained.

\shortsectionBf{Evaluation Metrics}
\label{subsec:predictive-metrics}

\shortsectionIt{RQ1: Predictive quality}
For each monitored sensor associated with a node $i \in \mathcal{T}$,
we assess both the predictive distribution and its point prediction.
The \emph{mean pointwise CRPS} from (\ref{eq:crps}) summarizes the quality
of the predictive distribution by averaging scores over the evaluated
time points. We also report the \emph{RMSE} between the observations and
the median of the predictive samples, which serves as the point prediction.
Both metrics are reported in the sensor's physical unit, and lower values
indicate better predictive accuracy.

We assess predictive uncertainty using the central $50\%$ and $90\%$
predictive intervals. \emph{Prediction interval coverage probability} (PICP)
is the fraction of observed values lying between an interval's lower and upper predictive quantiles.
For example, a calibrated $90\%$ interval should contain approximately
$90\%$ of observations. \emph{Mean interval width} is the average separation
of the same quantiles, expressed in the sensor's physical unit.
PICP close to nominal levels supports calibration, while narrower
intervals indicate sharper predictions when PICP is comparable.

\shortsectionIt{RQ2: Anomaly detection}
We evaluate anomaly detection at the node receiving the injected anomaly,
comparing its window-level alert decisions with the corresponding anomaly
labels. For a positively labeled window, an alert counts as a \emph{true
positive (TP)}, while the absence of an alert counts as a \emph{false
negative (FN)}. For a negatively labeled window, an alert counts as a
\emph{false positive (FP)} and no alert counts as a \emph{true negative (TN)}.

\begin{figure*}[t]
  \centering
  \includegraphics[width=\textwidth]{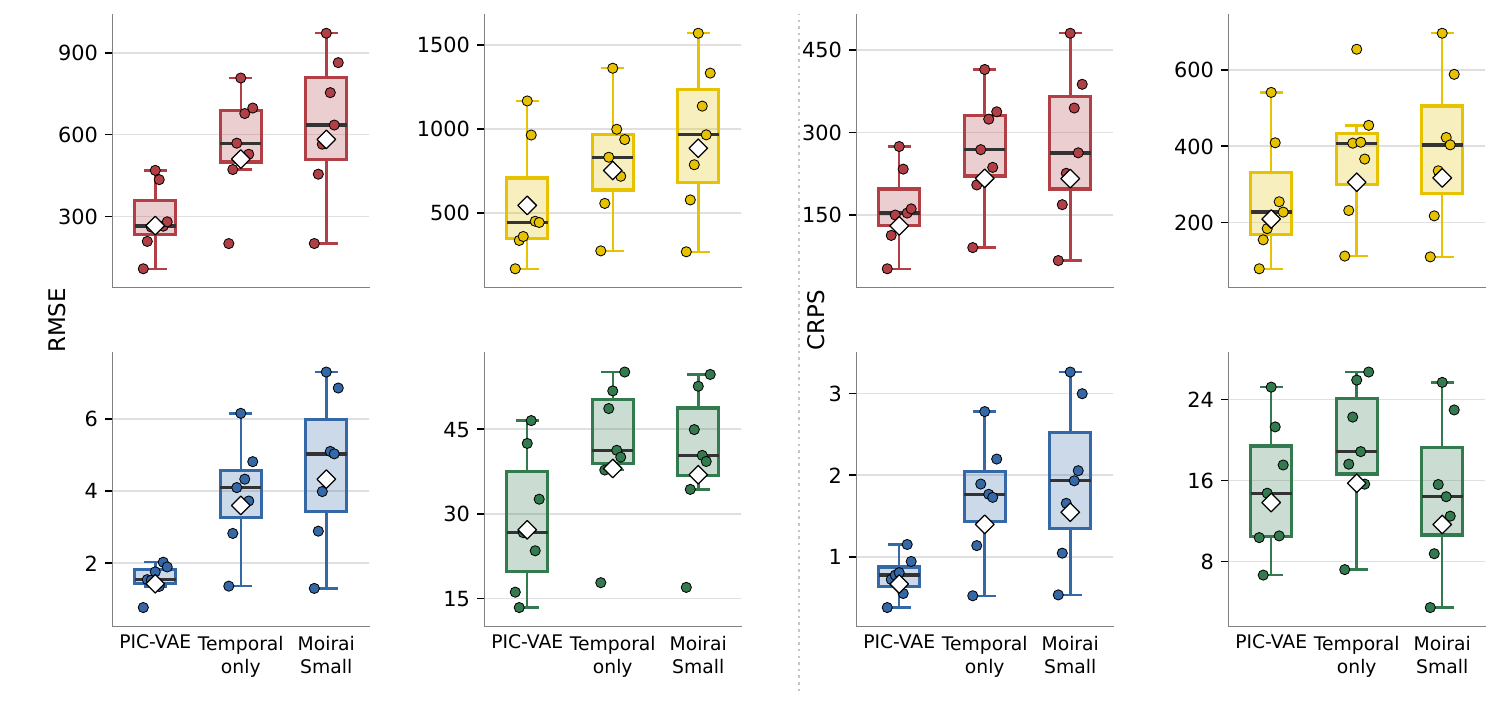}
  \caption{RQ1 predictive quality across seven held-out test files for the
  three fixed checkpoints reported in parentheses in Table~\ref{tab:rq1-sensor-metrics}.
  The four left panels show RMSE and the four right panels show CRPS.
  Colors identify \textcolor[HTML]{B33F46}{$N$: engine speed},
  \textcolor[HTML]{E6C200}{$D$: injection duration},
  \textcolor[HTML]{3568A6}{$F$: fuel rate}, and
  \textcolor[HTML]{337A4F}{$Y$: exhaust-gas temperature}.
}
  \label{fig:rq1-boxplots}
\end{figure*}

\begin{table*}[t]
\caption{RQ1: Sensor-wise predictive accuracy, prediction interval coverage
probability (PICP), and sharpness on the test set. Entries are mean $\pm$ sample standard deviation across $30$
paired \model/temporal-only configurations and $12$ Moirai configurations, with the default hyperparameter set (see Appendix~\ref{app:implementation}) results in parentheses.
}
\label{tab:rq1-sensor-metrics}
\centering
\scriptsize
\renewcommand{\rqresult}[2]{$\medmuskip=1mu #1\,(#2)$}
\setlength{\tabcolsep}{1pt}
\begin{tabular}{@{}llcccccc@{}}
\toprule
Model & Node & CRPS $\downarrow$ & RMSE $\downarrow$ & $\mathrm{PICP}_{50}$ &
$\mathrm{Width}_{50}\downarrow$ & $\mathrm{PICP}_{90}$ &
$\mathrm{Width}_{90}\downarrow$ \\
\midrule
Proposed
& $N$
& \rqresult{137.98\pm21.06}{130.00}
& \rqresult{306.89\pm37.46}{266.33}
& \rqresult{.407\pm.120}{.291}
& \rqresult{151.89\pm50.51}{99.42}
& \rqresult{.706\pm.128}{.610}
& \rqresult{368.57\pm122.42}{241.65} \\
($\mathcal G$)
& $D$
& \rqresult{217.01\pm20.42}{208.84}
& \rqresult{544.45\pm37.80}{544.85}
& \rqresult{.423\pm.055}{.443}
& \rqresult{290.36\pm32.75}{259.51}
& \rqresult{.740\pm.051}{.737}
& \rqresult{706.83\pm77.86}{638.73} \\
& $F$
& \rqresult{.700\pm.069}{.667}
& \rqresult{1.530\pm.136}{1.430}
& \rqresult{.390\pm.073}{.373}
& \rqresult{.676\pm.154}{.599}
& \rqresult{.673\pm.082}{.665}
& \rqresult{1.640\pm.374}{1.455} \\
& $Y$
& \rqresult{10.68\pm2.65}{13.83}
& \rqresult{23.24\pm3.99}{27.17}
& \rqresult{.489\pm.176}{.276}
& \rqresult{15.29\pm4.93}{10.86}
& \rqresult{.758\pm.171}{.537}
& \rqresult{37.11\pm11.96}{26.43} \\
\midrule
Temporal-only
& $N$
& \rqresult{215.10\pm20.73}{216.51}
& \rqresult{514.45\pm41.15}{510.25}
& \rqresult{.706\pm.029}{.691}
& \rqresult{481.13\pm44.92}{513.41}
& \rqresult{.902\pm.013}{.905}
& \rqresult{1179.39\pm110.26}{1277.20} \\
($\mathcal G_{\mathrm{temp}}$)
& $D$
& \rqresult{304.02\pm24.93}{305.41}
& \rqresult{742.16\pm52.28}{752.73}
& \rqresult{.576\pm.053}{.522}
& \rqresult{519.33\pm49.97}{494.77}
& \rqresult{.834\pm.037}{.790}
& \rqresult{1282.88\pm114.38}{1227.02} \\
& $F$
& \rqresult{1.446\pm.123}{1.397}
& \rqresult{3.675\pm.284}{3.602}
& \rqresult{.641\pm.045}{.589}
& \rqresult{2.856\pm.265}{2.714}
& \rqresult{.878\pm.020}{.848}
& \rqresult{7.000\pm.611}{6.701} \\
& $Y$
& \rqresult{14.64\pm2.01}{15.73}
& \rqresult{36.05\pm3.99}{38.04}
& \rqresult{.799\pm.046}{.750}
& \rqresult{35.42\pm4.55}{36.72}
& \rqresult{.916\pm.015}{.910}
& \rqresult{87.15\pm11.35}{93.77} \\
\midrule
Moirai 1.1-R & $N$
& \rqresult{187.16\pm60.39}{215.86}
& \rqresult{561.15\pm228.06}{582.18}
& \rqresult{.515\pm.021}{.536}
& \rqresult{276.27\pm65.23}{313.33}
& \rqresult{.868\pm.018}{.853}
& \rqresult{1144.04\pm237.92}{1169.38} \\
 & $D$
& \rqresult{269.04\pm70.02}{316.83}
& \rqresult{735.86\pm115.48}{885.26}
& \rqresult{.519\pm.015}{.526}
& \rqresult{354.57\pm64.02}{420.98}
& \rqresult{.866\pm.017}{.848}
& \rqresult{1306.80\pm197.44}{1482.82} \\
 & $F$
& \rqresult{1.302\pm0.385}{1.546}
& \rqresult{3.473\pm0.608}{4.330}
& \rqresult{.508\pm.023}{.536}
& \rqresult{1.770\pm0.341}{2.227}
& \rqresult{.859\pm.012}{.849}
& \rqresult{6.580\pm1.051}{7.863} \\
 & $Y$
& \rqresult{15.02\pm13.46}{11.66}
& \rqresult{29.74\pm6.31}{36.93}
& \rqresult{.498\pm.026}{.502}
& \rqresult{11.61\pm2.09}{14.64}
& \rqresult{.872\pm.022}{.856}
& \rqresult{44.07\pm7.08}{49.73} \\
\bottomrule
\end{tabular}
\end{table*}

We report the \emph{true-positive rate}
$\mathrm{TPR}=\mathrm{TP}/(\mathrm{TP}+\mathrm{FN})$, which measures the
fraction of positively labeled windows that trigger an alert, and the
\emph{false-positive rate}
$\mathrm{FPR}=\mathrm{FP}/(\mathrm{FP}+\mathrm{TN})$, which measures the
fraction of negatively labeled windows that trigger an alert. Higher TPR
indicates better detection of anomalous windows, while lower FPR indicates
fewer false alerts. For persistence $\rho$, we score the persistent alerts defined in
(\ref{eq:persistence}), so $\rho=1$ recovers the raw gate decisions. We apply
the same consecutive window requirement to the injected-anomaly labels, so
an anomaly becomes positively labeled from its $\rho$th window onward,
while its earlier windows remain negative. 
In addition, we also report the \emph{episode detection rate (EDR)}, the proportion of eligible anomaly episodes containing a
persistent true positive.

\shortsectionIt{RQ3: Counterfactual agreement}
We assess whether the predicted EGT response to a throttle intervention
agrees with the response contrast in each observed transition-baseline
pair. Evaluation focuses on the final window $X$, where the throttle action is
applied. For pair $j$ and time index $\ell$ within that window, we
define the observed and predicted effects on $Y$ as
\begin{align}
\delta^{\mathrm{obs}}_{j,\ell}
 &=\bigl(Y^{\mathrm{tr}}_{j,X,\ell}
       -\overline Y^{\mathrm{tr}}_{j,X-1}\bigr)
   -\bigl(Y^{\mathrm{base}}_{j,X,\ell}
       -\overline Y^{\mathrm{base}}_{j,X-1}\bigr),
\label{eq:rq3-observed-effect}\\
\delta^{(s)}_{j,\ell}
 &=\widehat Y^{\mathrm{do},(s)}_{j,X,\ell}
   -\widehat Y^{\mathrm{base},(s)}_{j,X,\ell}
\label{eq:rq3-pred_dist}
\end{align}
Here, $\mathrm{tr}$ and $\mathrm{base}$ denote the observed transition and
matched baseline trajectories, and each overbar denotes the mean EGT in
the preceding window, $X-1$. Equation~(\ref{eq:rq3-observed-effect}) first
measures the final-window change relative to that mean in each trajectory,
then subtracts the baseline change from the transition change. The target
therefore compares changes in EGT rather than absolute final-window levels,
accounting for differences in the trajectories' preceding EGT levels.

\begin{table*}[t]
  \caption{RQ2: anomaly detection results. TPR/FPR (\%) for nodes
$i\in\mathcal{T}$ by persistence $\rho$ and percentile $\alpha$,
pooled over $10$ seeds reported.}
  \label{tab:rq2-anomaly-detection}
  \centering
  \scriptsize
  \setlength{\tabcolsep}{1.6pt}
  \renewcommand{\arraystretch}{0.96}
  \begin{tabular*}{\textwidth}{@{\extracolsep{\fill}}cc*{16}{r}@{}}
  \toprule
  & & \multicolumn{8}{c}{$\alpha=95$}
    & \multicolumn{8}{c}{$\alpha=99$} \\
  \cmidrule(lr){3-10}\cmidrule(l){11-18}
  & & \multicolumn{2}{c}{$\rho=1$} & \multicolumn{2}{c}{$\rho=2$}
    & \multicolumn{2}{c}{$\rho=5$} & \multicolumn{2}{c}{$\rho=10$}
    & \multicolumn{2}{c}{$\rho=1$} & \multicolumn{2}{c}{$\rho=2$}
    & \multicolumn{2}{c}{$\rho=5$} & \multicolumn{2}{c}{$\rho=10$} \\
  \cmidrule(lr){3-4}\cmidrule(lr){5-6}\cmidrule(lr){7-8}\cmidrule(lr){9-10}
  \cmidrule(lr){11-12}\cmidrule(lr){13-14}\cmidrule(lr){15-16}\cmidrule(l){17-18}
  Node & Anomaly & TPR & FPR & TPR & FPR & TPR & FPR & TPR & FPR
       & TPR & FPR & TPR & FPR & TPR & FPR & TPR & FPR \\
  \midrule
  $N$ & Clean & -- & 3.08 & -- & 0.72 & -- & 0.03 & -- & 0.00 & -- & 1.32 & -- & 0.10 & -- & 0.00 & -- & 0.00 \\
  $N$ & $0$ & 99.62 & 2.90 & 99.45 & 0.75 & 98.72 & 0.13 & 98.32 & 0.07 & 99.96 & 1.26 & 99.96 & 0.11 & 99.93 & 0.02 & 99.79 & 0.01 \\
  $N$ & G & 99.96 & 2.91 & 99.91 & 0.75 & 99.80 & 0.13 & 99.37 & 0.08 & 99.77 & 1.26 & 99.57 & 0.11 & 98.92 & 0.02 & 97.49 & 0.01 \\
  $N$ & $+2\sigma$ & 99.92 & 2.91 & 99.91 & 0.75 & 99.87 & 0.13 & 100.00 & 0.08 & 99.96 & 1.26 & 99.91 & 0.11 & 99.80 & 0.02 & 99.58 & 0.01 \\
  $N$ & $-2\sigma$ & 99.81 & 2.91 & 99.61 & 0.75 & 98.72 & 0.12 & 98.33 & 0.07 & 100.00 & 1.26 & 100.00 & 0.11 & 100.00 & 0.02 & 100.00 & 0.01 \\
  \addlinespace[1pt]
  $D$ & Clean & -- & 4.08 & -- & 1.09 & -- & 0.06 & -- & 0.00 & -- & 0.63 & -- & 0.11 & -- & 0.00 & -- & 0.00 \\
  $D$ & $0$ & 97.06 & 5.33 & 96.52 & 2.54 & 95.14 & 1.65 & 94.46 & 1.64 & 75.91 & 1.10 & 74.32 & 0.59 & 72.31 & 0.52 & 72.51 & 0.58 \\
  $D$ & G & 92.12 & 5.21 & 87.14 & 2.42 & 78.44 & 1.51 & 72.51 & 1.49 & 76.45 & 0.83 & 68.62 & 0.32 & 60.00 & 0.22 & 52.58 & 0.22 \\
  $D$ & $+2\sigma$ & 88.73 & 5.32 & 84.85 & 2.52 & 78.38 & 1.61 & 73.62 & 1.61 & 71.82 & 1.12 & 68.73 & 0.60 & 64.08 & 0.52 & 60.15 & 0.57 \\
  $D$ & $-2\sigma$ & 87.31 & 5.32 & 83.28 & 2.47 & 74.17 & 1.45 & 66.42 & 1.26 & 64.72 & 2.35 & 61.35 & 1.73 & 55.98 & 1.37 & 54.61 & 1.01 \\
  \addlinespace[1pt]
  $F$ & Clean & -- & 3.59 & -- & 0.61 & -- & 0.00 & -- & 0.00 & -- & 0.71 & -- & 0.11 & -- & 0.00 & -- & 0.00 \\
  $F$ & $0$ & 98.31 & 3.51 & 97.74 & 0.69 & 95.84 & 0.09 & 94.74 & 0.04 & 97.03 & 0.71 & 95.57 & 0.12 & 91.88 & 0.00 & 88.00 & 0.00 \\
  $F$ & G & 99.96 & 3.51 & 99.91 & 0.69 & 99.66 & 0.10 & 99.58 & 0.05 & 99.58 & 0.70 & 99.23 & 0.11 & 97.71 & 0.00 & 94.57 & 0.00 \\
  $F$ & $+2\sigma$ & 99.89 & 3.51 & 99.74 & 0.69 & 99.53 & 0.10 & 98.12 & 0.05 & 99.89 & 0.70 & 99.83 & 0.11 & 99.66 & 0.00 & 98.96 & 0.00 \\
  $F$ & $-2\sigma$ & 99.20 & 3.52 & 98.58 & 0.69 & 97.10 & 0.08 & 94.15 & 0.04 & 99.20 & 0.70 & 98.62 & 0.11 & 97.37 & 0.00 & 95.20 & 0.00 \\
  \addlinespace[1pt]
  $Y$ & Clean & -- & 6.01 & -- & 2.20 & -- & 0.07 & -- & 0.00 & -- & 1.31 & -- & 0.17 & -- & 0.00 & -- & 0.00 \\
  $Y$ & $0$ & 89.85 & 5.76 & 89.78 & 2.20 & 89.55 & 0.28 & 87.82 & 0.14 & 89.61 & 1.28 & 89.51 & 0.19 & 89.19 & 0.04 & 87.45 & 0.03 \\
  $Y$ & G & 89.04 & 5.76 & 88.94 & 2.20 & 89.07 & 0.28 & 88.38 & 0.14 & 88.60 & 1.28 & 88.14 & 0.19 & 87.03 & 0.03 & 84.13 & 0.02 \\
  $Y$ & $+2\sigma$ & 88.84 & 5.76 & 88.56 & 2.20 & 87.99 & 0.27 & 85.42 & 0.14 & 88.33 & 1.28 & 87.72 & 0.19 & 86.19 & 0.03 & 82.29 & 0.02 \\
  $Y$ & $-2\sigma$ & 88.94 & 5.76 & 88.79 & 2.20 & 88.77 & 0.28 & 88.01 & 0.14 & 88.94 & 1.28 & 88.71 & 0.19 & 88.29 & 0.04 & 86.90 & 0.03 \\
  \bottomrule
  \end{tabular*}
\end{table*}

Equation~(\ref{eq:rq3-pred_dist}) constructs a predicted effect by subtracting
the decoded baseline EGT from the decoded intervention EGT for the same
sample index $s$. These paired predictions share the abducted innovations
at non-intervened nodes. The resulting samples
$\{\delta^{(s)}_{j,\ell}\}_{s=1}^{S}$ form the predicted effect distribution
at each final-window time point. A positive effect denotes higher EGT under
the intervention than under the baseline, while a negative effect denotes
lower EGT.

We summarize agreement using two complementary metrics. For \emph{direction
agreement}, we average the observed effect $\delta^{\mathrm{obs}}_{j,\ell}$ over time index $\ell$ and the predicted
effect $\delta^{(s)}_{j,\ell}$ over both $s$ and $\ell$ for each matched pair, then compare their
signs. Direction agreement is the percentage of pairs with matching signs with
higher values indicating better agreement on the direction of the mean
response. It does not assess its magnitude or uncertainty.

\emph{Effect CRPS} evaluates the full predicted effect distribution using
(\ref{eq:crps}). We score $\{\delta^{(s)}_{j,\ell}\}_{s=1}^{S}$ against
$\delta^{\mathrm{obs}}_{j,\ell}$ at each final-window time point, then average
the scores over time points and matched pairs. This metric assesses the
magnitude and uncertainty of the predicted response in the physical unit
of $Y$, with lower values indicating better predictive agreement.

As a reference, we use a no-response forecast with
$\delta^{(s)}_{j,\ell}=0,\ \forall \ s\in\{1,\ldots,S\}$, representing no EGT
effect from the intervention. A lower effect CRPS than this reference
indicates that the modeled response predicts the observed contrasts better
than assuming no response.

\shortsectionIt{RQ4: Gating Ablation}
We compare the three gating policies using the window-level TPR and FPR
, with identical persistence-filtered ground-truth labels as described in RQ2.

\shortsectionIt{RQ5: Generalization capability}
For nominal prediction, we report CRPS, RMSE, and $\mathrm{PICP}_{90}$
separately for $X$ and $F$ using the RQ1 protocol. Since fault annotations are provided at the
actuator level, we label any window with an anomalous timestamp as a potential
anomaly and combine the persistent node alerts from
(\ref{eq:persistence}) into an actuator alert:
\begin{equation}
a_k^{(\mathrm{act})}=a^{(N)}_{X,k}\lor a^{(N)}_{F,k}.
\label{eq:damadics-actuator-alarm}
\end{equation}
Thus, persistence is applied independently to each node as described in RQ2 before taking the
logical OR. We report actuator-level TPR and FPR for anomaly detection results as defined for RQ2 for $\alpha\in\{99,99.5\}$, and
$\rho\in\{1,2,3,5,10\}$.

\shortsectionIt{Additional sensitivity experiments}
We report both RMSE and CRPS in sensor data units for each monitored node.

\section{Results and Discussion}

We use a common \model reference configuration for RQs $1, 2, 3,$ and $4$. 
It provides a compromise between anomaly detection and
counterfactual agreement, although task-specific configurations can improve
one at the cost of the other. The RQ1 temporal-only
counterpart uses the same hyperparameters with contemporaneous graph edges
removed. RQ5 uses a separate configuration with its own graph
structure for the DAMADICS dataset. The
hyperparameters, optimization settings, and loss weights for these configurations are given in Appendix~\ref{app:implementation}.

\shortsectionBf{RQ1: Effect of Graph Structure}
We report the mean and standard deviation over
30 hyperparameter configurations on the held-out test set in Table~\ref{tab:rq1-sensor-metrics} for both \model and its temporal-only counterpart.
We also report mean $\pm$ sample standard deviation across $12$
Moirai configurations spanning Small, Base, and Large model sizes.
 Both aggregates span $16\mathrm{s}$ and
$32\mathrm{s}$ window lengths sampled at $0.5\mathrm{Hz}$ with $X\in\{8,16\}$ windows per trajectory. Parenthesized
Moirai results use the Small model plotted in Fig.~\ref{fig:rq1-r30-reconstruction},
matching the \model model hyperparameters used for reporting
 (see Appendix~\ref{app:implementation} for details).
Compared to the temporal-only baseline, \model reduces mean CRPS by $35.9\%$ for 
node $N$, $28.6\%$ for node $D$, $51.6\%$ for node $F$, and $27.0\%$ for node 
$Y$ averaged over hyperparameter configurations. Similarly, per-sensor RMSE 
decreases by $40.3\%$ for node $N$, $26.6\%$ for node $D$, $58.4\%$ for node $F$,
 and $35.5\%$ for node $Y$.
  Since the temporal-only baseline retains the same node-local hidden widths, temporal
  dependencies, training procedure, and hyperparameters, these improvements
  support the predictive contribution of causal parent information beyond
temporal autocorrelation alone. The improvement is accompanied by much narrower
 predictive intervals, showing that the graph-based model produces sharper and
  more informative forecasts. However, its PICP
is generally below the nominal level, whereas the temporal-only model obtains
 PICP closer to $90\%$ by producing intervals approximately $1.8-4.3$ times wider.
  The graph therefore improves accuracy and
sharpness but is overconfident. Calibration varies across configurations, as
 seen by the reported PICP standard deviations.
 We visualize the reconstruction results over one
$2000$ second interval from a test log in Figure~\ref{fig:rq1-r30-reconstruction}, and summarize
 variation across the test files 
for each model reported in parentheses in Table~\ref{tab:rq1-sensor-metrics} in Figure~\ref{fig:rq1-boxplots}.
We note that \model has much less variation in predictive quality across
 the test files compared to both the temporal-only model and Moirai-Small, while also
 generally achieving lower median RMSE and CRPS. 
 This suggests that the graph-based model is more robust to variations in the test data,
  likely due to its ability to leverage causal relationships between nodes.

\shortsectionBf{RQ2: Simulated Anomaly Detection}
We report the anomaly detection results pooled over monitored nodes, perturbation types, and $10$
seeds in Tables~\ref{tab:rq2-episode-detection} and ~\ref{tab:rq2-anomaly-detection}. We see that episode
 detection decreases from $97.13\%$ to $90.74\%$ at $\alpha=95$
and from $94.36\%$ to $85.81\%$ at $\alpha=99$ as $\rho$ increases from $1$
to $10$. These rates include only episodes with at least $\rho$ consecutive
anomalous windows, suggesting that \model distinguishes corrupted anomalies from nominal
measurements without relying on an excessively sensitive threshold. At
$\alpha=99$, requiring two consecutive gate rejections ($\rho=2$) retains
an episode detection rate of $91.71\%$ while limiting the maximum false-positive
rate across nodes on clean test data to $0.17\%$. Stronger detection for $N$
and $F$ in Table~\ref{tab:rq2-anomaly-detection} suggests that their graph-temporal context makes corruptions easier
to distinguish from nominal variation. Also, weaker detection for $D$ and $Y$
reflect differences in the accuracy and sharpness of their predictive
distributions, and can also be due to a higher level of phyiscal sensor noise
 compared to other measurements. In general, longer persistence further
  suppresses false alerts, but delays alerts and can leave shorter anomalies undetected.
  Moreover, the tradeoff between TPR and FPR is affected by the choice of $\alpha$ and $\rho$
  as expected, with a lower $\rho$ and lower $\alpha$ yielding higher TPR but at the cost of higher FPR,
  and a higher $\rho$ and higher $\alpha$ yielding lower FPR but at the cost of lower TPR.
  Therefore, the choice of $\alpha$ and $\rho$ should be made based on the specific application
   requirements and the acceptable tradeoff between TPR and FPR. 
  Note that all nodes had the same $\rho$ and $\alpha$ applied in our experiments, so exploring different 
  combinations for each node simultaneously could improve overall detection performance.

\begin{table}[t]
  \caption{RQ2 episode detection pooled over monitored nodes, perturbation
  types, and ten seeds for \model. Eligible injected episodes
  contain at least $\rho$ consecutive anomalous windows.}
  \label{tab:rq2-episode-detection}
  \centering
  \scriptsize
  \setlength{\tabcolsep}{5pt}
  \begin{tabular}{@{}crrr@{}}
  \toprule
  Persistence $\rho$ & Eligible episodes & EDR, $\alpha=95$ & EDR, $\alpha=99$ \\
  \midrule
  1  & 5,298 & 97.13 & 94.36 \\
  2  & 5,298 & 96.26 & 91.71 \\
  5  & 4,128 & 93.92 & 88.20 \\
  10 & 2,312 & 90.74 & 85.81 \\
  \bottomrule
  \end{tabular}
\end{table}

\shortsectionBf{RQ3: Counterfactual Agreement}
Across $346$ baseline-transition trajectory pairs from the test data,
\model agrees with the observed effect direction for $76.01\%$ of pairs.
Its effect CRPS is $57.21$, compared with $69.17$ for the zero-effect
reference, corresponding to an absolute reduction of $11.96$ and a relative
reduction of $17.29\%$. Together, these results shown in Table~\ref{tab:rq3-counterfactual-agreement} suggest that the learned
structural mechanisms capture a meaningful EGT response to throttle
interventions. Nevertheless, we observe discrepancies in direction and magnitude.
 Although we find support for the plausibility of the model's
counterfactual responses, we do not establish identification of
physical causal effects, as we evaluate using manually paired observational
transitions rather than controlled interventions which is not available in the dataset.

\begin{figure}[!t]
  \centering
  \includegraphics[width=0.9\columnwidth]{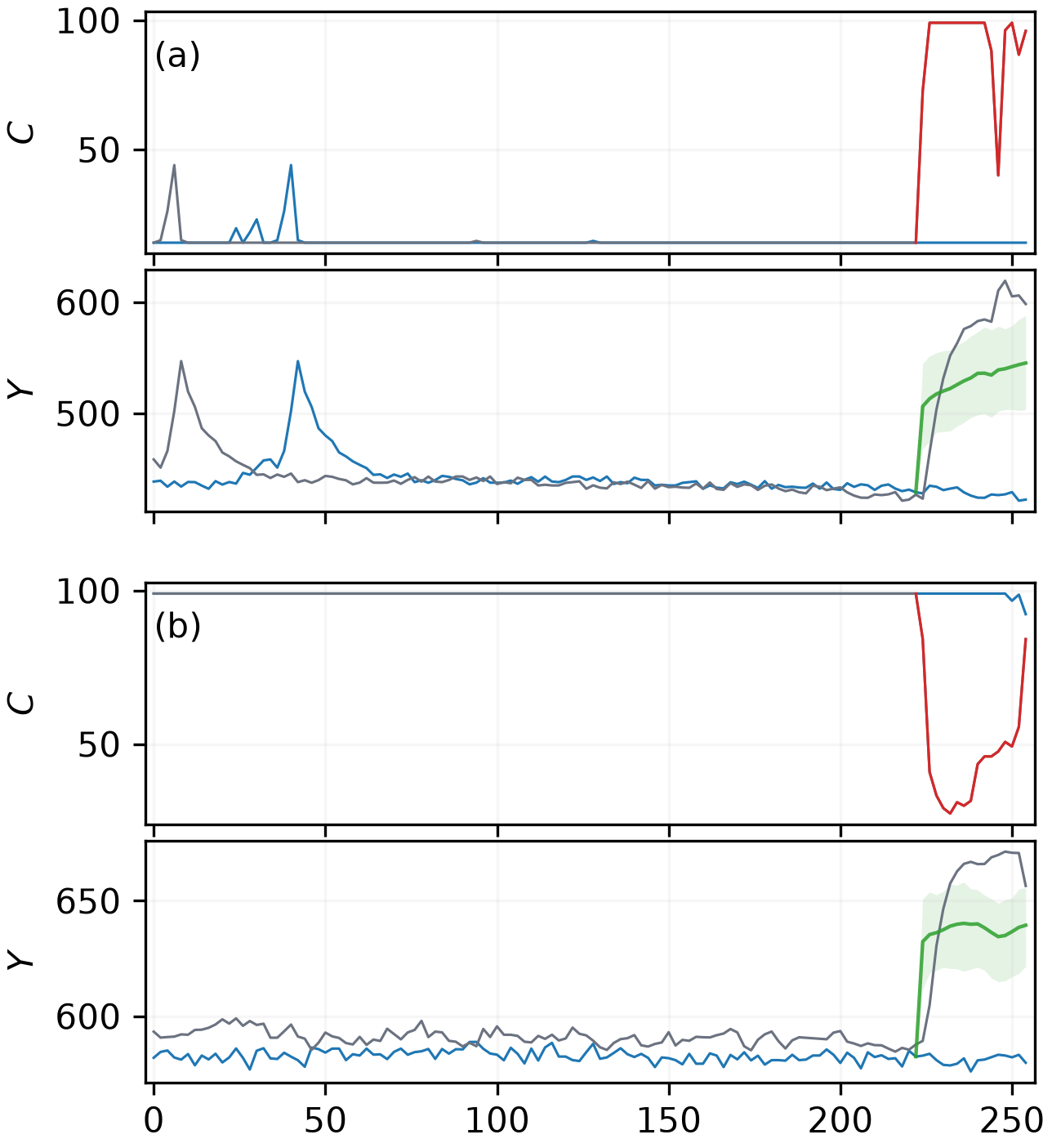}
  \caption{Selected RQ3 counterfactual examples for $2$ baseline-transition trajectory pairs. \textcolor{blue}{Blue} denotes the observed baseline trajectory, \textcolor{gray}{gray} the
  observed matched transition, \textcolor{Red}{red} the final-window throttle intervention,
  and \textcolor{Green}{green} the mean counterfactual EGT response - shaded region is its
  central $90\%$ interval.}
  \label{fig:rq3-r30-counterfactual-examples}
\end{figure}

\begin{table}[b]
  \caption{RQ3 counterfactual agreement for \model.}
  \label{tab:rq3-counterfactual-agreement}
  \centering
  \scriptsize
  \setlength{\tabcolsep}{5pt}
  \begin{tabular}{@{}lr@{}}
  \toprule
  Metric & Result \\
  \midrule
  Direction agreement ($\%$) $\uparrow$ & $76.01$ \\
  Effect CRPS $\downarrow$ & $57.21$ \\
  Zero-effect CRPS $\downarrow$ & $69.17$ \\
  Relative CRPS reduction ($\%$) $\uparrow$ & $17.29$ \\
  \bottomrule
  \end{tabular}
\end{table}

\shortsectionBf{RQ4: Gating Ablation}
\begin{figure*}[!t]
  \centering
  \includegraphics[width=\textwidth]{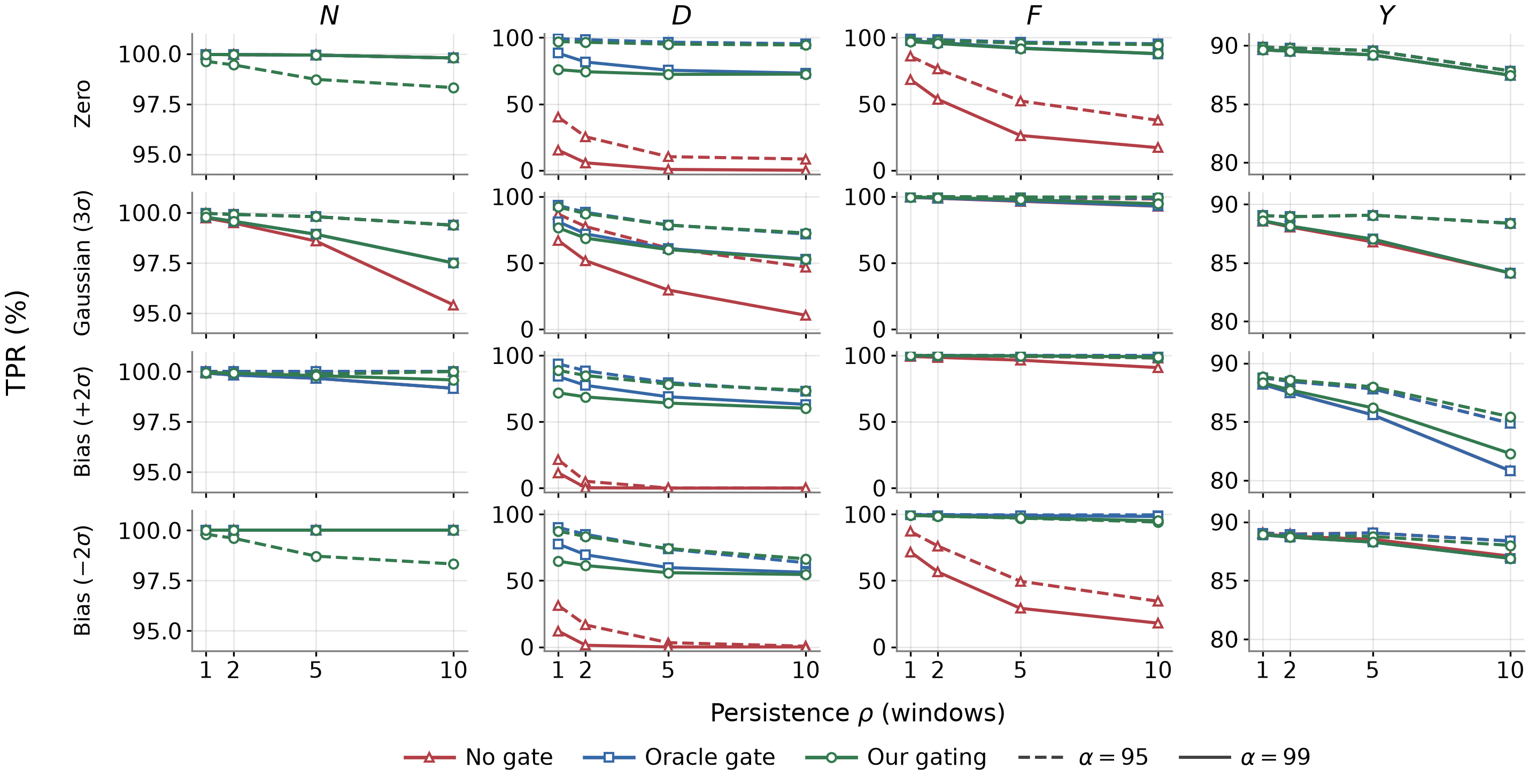}
  \caption{RQ4:True positive rate (TPR) versus alert persistence $\rho$.}
  \label{fig:rq4-gating-tpr}

  \vspace{\floatsep}
  \includegraphics[width=\textwidth]{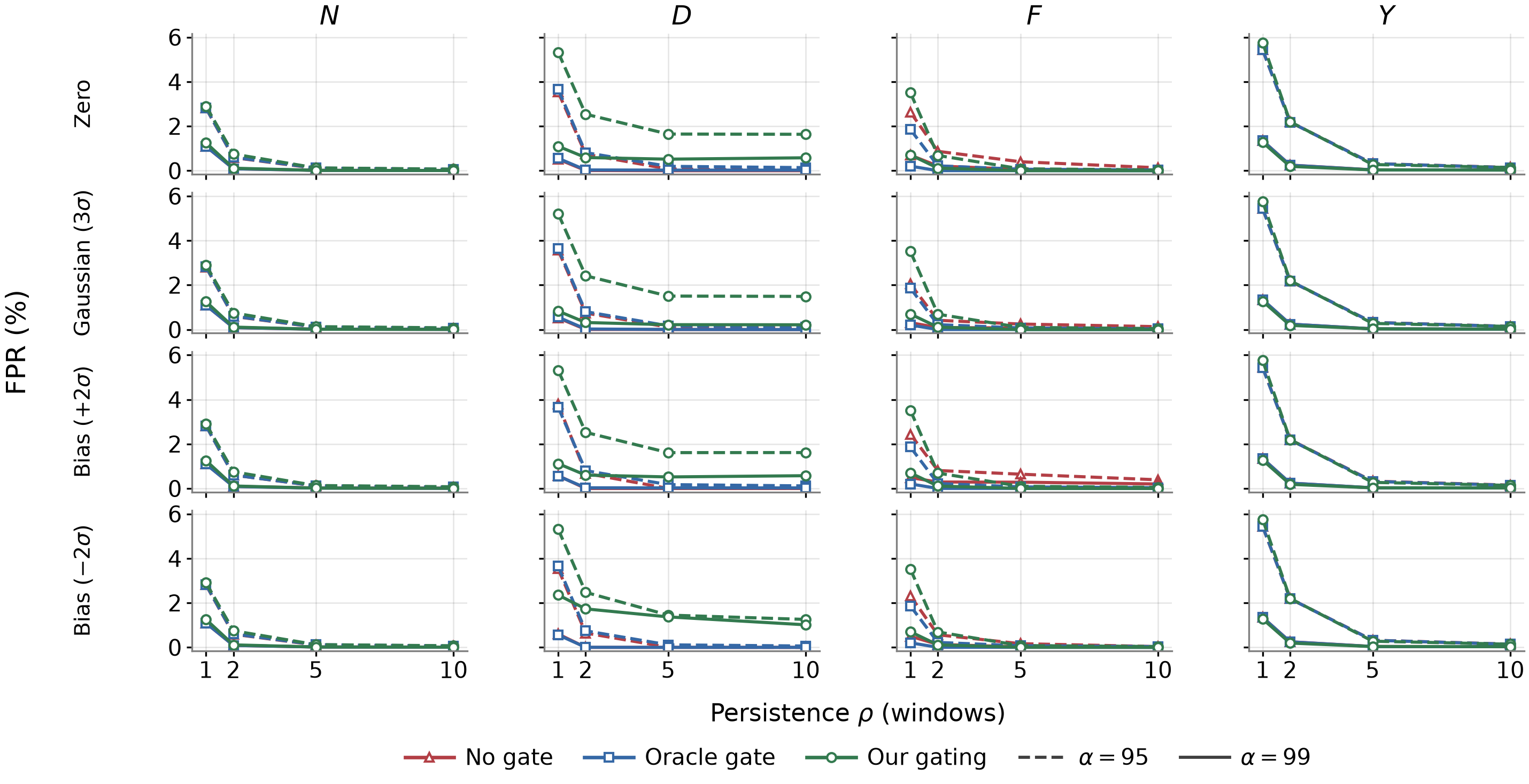}
  \caption{RQ4: False positive rate (FPR) versus alert persistence $\rho$.}
  \label{fig:rq4-gating-fpr}
\end{figure*}

\begin{figure*}[!t]
  \centering
  \includegraphics[width=\textwidth]{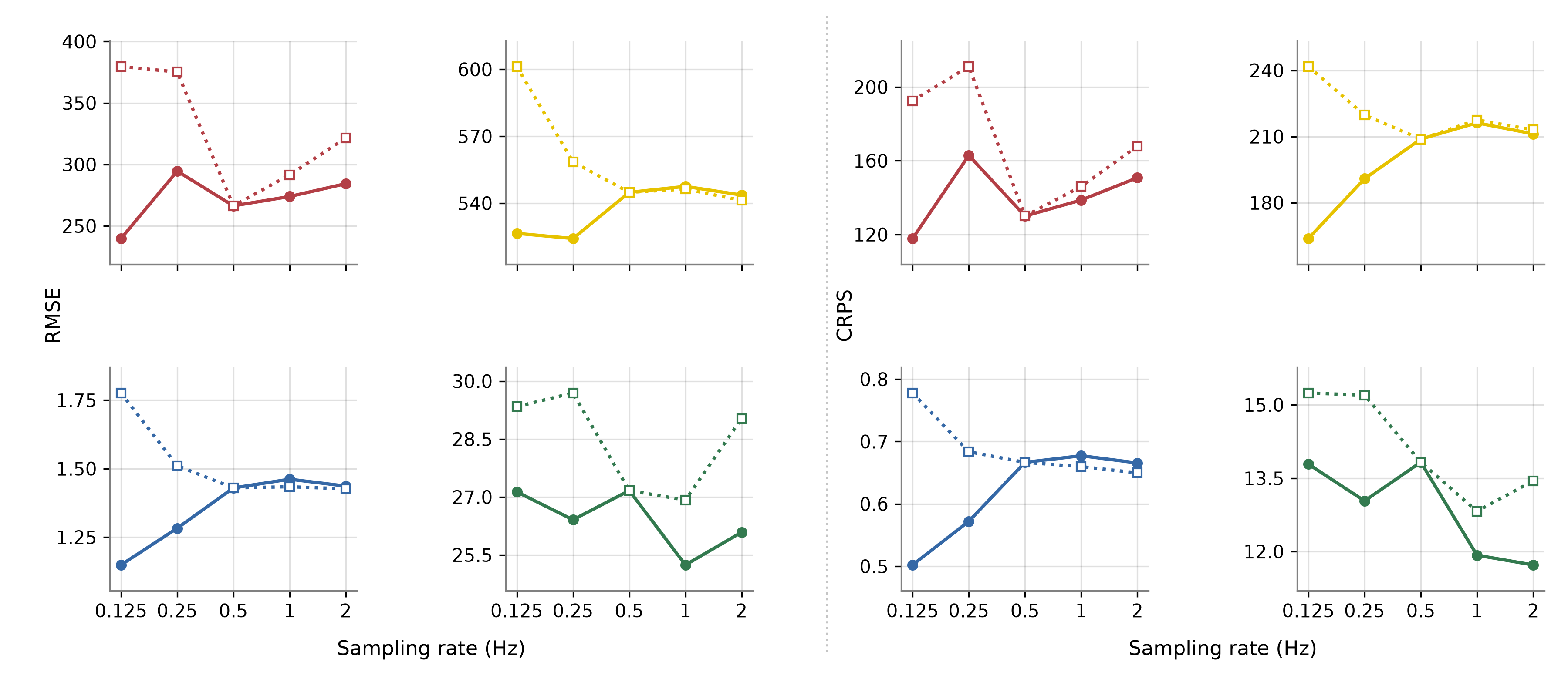}
  \caption{Sampling-rate ablation on the drone dataset. Colors identify
  \textcolor[HTML]{B33F46}{$N$: engine speed},
  \textcolor[HTML]{E6C200}{$D$: injection duration},
  \textcolor[HTML]{3568A6}{$F$: fuel rate}, and
  \textcolor[HTML]{337A4F}{$Y$: exhaust-gas temperature}.
  Solid curves with filled circles denote $d=8$ and dotted curves with hollow
  squares denote $L/d=2$, where $L$ is the number of samples per window.
  Window duration and stride are fixed at $32\,\mathrm{s}$.}
  \label{fig:hz-ablation-combined}

  \vspace{\floatsep}
  \includegraphics[width=\textwidth]{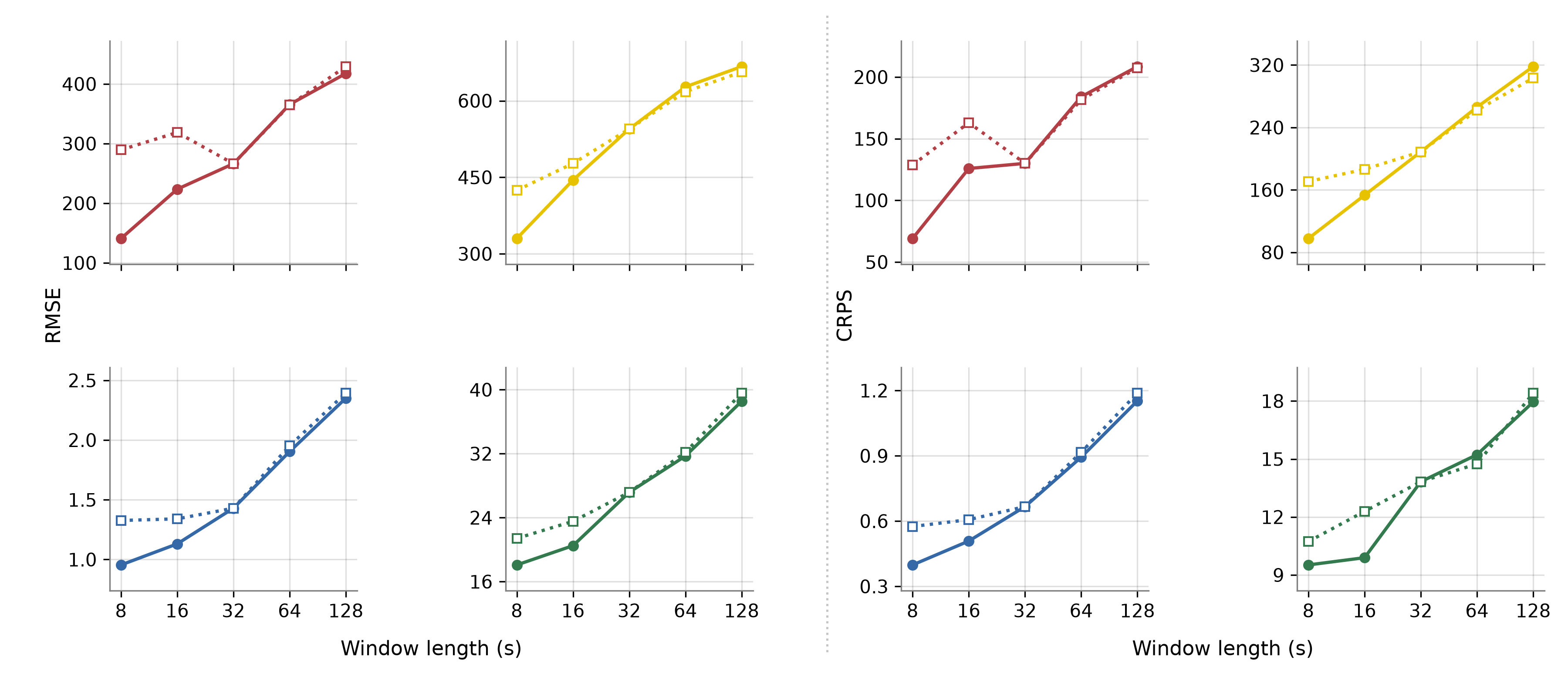}
  \caption{Window-length ablation on the drone dataset. Colors identify
  \textcolor[HTML]{B33F46}{$N$: engine speed},
  \textcolor[HTML]{E6C200}{$D$: injection duration},
  \textcolor[HTML]{3568A6}{$F$: fuel rate}, and
  \textcolor[HTML]{337A4F}{$Y$: exhaust-gas temperature}.
  Solid curves with filled circles denote $d=8$ and dotted curves with hollow
  squares denote $L/d=2$, where $L$ is the number of samples per window.
  Sampling rate is fixed at $0.5\,\mathrm{Hz}$, and stride equals window duration.}
  \label{fig:window-length-ablation-combined}
\end{figure*}

Figures~\ref{fig:rq4-gating-tpr} and~\ref{fig:rq4-gating-fpr} report TPR
and FPR, respectively, across alert-persistence thresholds for no gate, our
gating, and oracle gate under the $4$ injected anomaly types. All three
policies retain CRPS-based scoring and alert persistence, so the comparison
isolates the effect of state selection on the historical context.

The clearest benefits of gating occur at $D$ and $F$, particularly for
zero replacement and sustained offsets. At $\alpha=99$ and $\rho=5$,
our gating raises TPR for zero replacement at $D$ from $0.66\%$ without
gating to $72.31\%$, compared with $75.44\%$ for oracle gating.
For a $-2\sigma$ bias at $F$, TPR increases from $29.13\%$ to
$97.37\%$, approaching the oracle value of $99.06\%$.
These improvements show that changing the propagated state can preserve
detection over consecutive corrupted windows even when the scoring rule
and thresholds are held fixed.

This pattern is consistent with contamination of the temporal context
when corrupted measurement-informed states are repeatedly propagated under the no gate
policy. Here, later predictions can become compatible with the corrupted
measurements due to repeated enforcement of faulty readings,
 interrupting the consecutive threshold crossings required for a
persistent alert. Our gating mechanism of replacing rejected 
states with context-only estimates
limits this undesirable feedback loop. Thus, gating contributes
 most where state propagation otherwise weakens
the distinction between persistent corruption and nominal behavior. Furthermore, our gating generally achieves a TPR close to oracle gating despite
selecting states without access to corruption labels, showing correct
learned behavior. Although no gate sometimes yields a lower FPR than our
gating mechanism (Fig.~\ref{fig:rq4-gating-fpr}), this usually comes with a substantial
decrease in TPR, particularly at $D$ and $F$ for zero replacement and
sustained offsets.

\shortsectionBf{RQ5: Generalization capability}
We report both nominal predictive quality and anomaly detection performance
 on actuator 1 of the DAMADICS dataset.

\shortsectionIt{Nominal predictive quality}
We summarize the nominal prediction of rod
displacement $X$ and flow $F$ in Table~\ref{tab:rq5-nominal-prediction}, pooling scored samples across the three
nominal test days. \model achieves pooled RMSE of $0.900$ for $X$ and $5.873$ for $F$ in
their respective physical units. 
These results illustrate the applicability of our modeling framework
to a different physical system. Uncertainty calibration remains
a limitation since the central $90\%$ intervals contain only $15.5\%$ of
observed $X$ values and $37.1\%$ of observed $F$ values, showing that the
prediction intervals are poorly calibrated and \model is overconfident.

\shortsectionIt{Real-world Anomaly detection}
We report actuator-level anomaly detection by pooling window counts over the $3$ retained fault days and $10$ Monte Carlo inference seeds in 
Table~\ref{tab:rq5-actuator-detection}.
 At $\rho = 1$, FPR is higher than at the other persistence levels,
 indicating that many false alerts do not persist for consecutive windows.
  At $\rho=5$, increasing $\alpha$ from $99$ 
to $99.5$ reduces FPR from $3.37\%$ to $2.20\%$ while retaining TPR of $93.07\%$.
Increasing persistence $\rho$ reduces the reported FPR at the cost of TPR.
However, these rates do not compare detection on a fixed set of positive windows since
an anomaly is positively labeled from its $\rho$th window onward.
Nevertheless, the results show high TPR on the retained $3$ anomaly days despite the nominal calibration issues reported above,
showcasing the real world applicability of \model for any general physical system with a known reduced-order graph structure.

\shortsectionBf{Additional sensitivity experiments}
We complement our task-specific results on the drone dataset with a sensitivity analysis on the
sampling rate and window duration hyperparameters.

\shortsectionIt{Sampling rate}
We observe no consistent improvement in nodewise RMSE or CRPS as
the sampling rate increases. At $0.25$ and $0.125\,\mathrm{Hz}$,
we obtain lower RMSE and CRPS for every monitored sensor by retaining
$d=8$ rather than reducing it to $4$ and $2$, respectively, to
maintain $L/d=2$. This improvement is consistent with the greater representational
capacity afforded by the larger latent space. At $1$ and $2\,\mathrm{Hz}$, increasing the latent
dimension to $16$ and $32$ yields mixed per-sensor results.
Thus, these experiments favor retaining $d=8$ at the lower
rates but do not indicate a universally preferable sampling rate.

\begin{table}[t]
  \caption{RQ5: nominal predictive quality on actuator 1 of 
  DAMADICS pooled over scored samples from the three held-out nominal test days. CRPS and RMSE
  retain each sensor's original unit.}
  \label{tab:rq5-nominal-prediction}
  \centering
  \small
  \setlength{\tabcolsep}{6pt}
  \begin{tabular}{@{}lrrr@{}}
    \toprule
    Node & CRPS $\downarrow$ & RMSE $\downarrow$ & $\mathrm{PICP}_{90}$ \\
    \midrule
    $X$ & 0.658 & 0.900 & .155 \\
    $F$ & 3.929 & 5.873 & .371 \\
    \bottomrule
  \end{tabular}
\end{table}

\shortsectionIt{Window duration}
We observe a clear decrease in predictive quality as window length
increases in general, both for $d=8$ and $L/d=2$.  At shorter lengths, maintaining $L/d=2$ worsens both metrics for all monitored
sensors. At longer durations, increasing the latent dimension $d$ produces
only negligible changes. Thus, increasing $d$ alone does
not recover the predictive quality obtained with shorter windows.

A plausible explanation is that shorter windows allow us to refresh
the observation-informed history more frequently while predicting
shorter target trajectories, making changes in system behavior easier
to track. However, we cannot attribute the improvement to either
mechanism alone, since changing window duration also changes the span of
available parent measurements and the physical duration of trajectories while training.
 We therefore interpret the trend as a combined effect of
our windowing choices.

\begin{table}[b]
  \caption{RQ5: actuator-level TPR/FPR (\%) on actuator 1, pooled over three retained fault days and ten
  Monte Carlo inference seeds. Alerts combine persistent $X$ and $F$
  decisions using (\ref{eq:damadics-actuator-alarm}).}
  \label{tab:rq5-actuator-detection}
  \centering
  \small
  \setlength{\tabcolsep}{6pt}
  \begin{tabular}{@{}crrrr@{}}
    \toprule
    & \multicolumn{2}{c}{$\alpha=99$}
    & \multicolumn{2}{c}{$\alpha=99.5$} \\
    \cmidrule(lr){2-3}\cmidrule(l){4-5}
    $\rho$ & TPR & FPR & TPR & FPR \\
    \midrule
    1  & 95.13 & 8.37 & 94.87 & 6.00 \\
    2  & 93.81 & 5.25 & 93.81 & 3.76 \\
    3  & 93.58 & 4.31 & 93.58 & 2.99 \\
    5  & 93.07 & 3.37 & 93.07 & 2.20 \\
    10 & 91.67 & 2.17 & 90.24 & 1.34 \\
    \bottomrule
  \end{tabular}
\end{table}

\section{Conclusion}
We presented \model, a physics-informed generative state-space model for
robotic subsystem monitoring, trained on real engine telemetry from a heavy-lift drone. Physics-informed graph structure improves reconstruction
accuracy over a temporal-only baseline, while gated state propagation and
persistent alerts support detection of simulated sensor anomalies with low
false-positive rates. Results support combining structural knowledge with learned dynamics for
robotic digital twins, although predictive uncertainty remains overconfident
and observational comparisons do not establish physical causal effects.
Future work will address uncertainty calibration and broader validation on real
faults, as well as on controlled interventions along with causal identifiability.

\appendix[Hyperparameters and Computing Environment]
\label{app:implementation}

\shortsectionBf{Selected VAE configurations}
For both VAE configurations, we build a training curriculum that allocates $100$ epochs each
to reconstruction pretraining, temporal-prior warmup, exogenous-noise KL
warmup, full VAE training, and masked target prediction refinement for a total of $500$ epochs.
 We use  $S=300$ samples for both datasets to create empirical distributions and perform nominal predictive evaluation.
 Similarly, we use $S=100$ for both anomaly detection and counterfactual
evaluation. For each of the $10$ inference seeds, we draw $S$ samples for each monitored
node at each evaluated window, keeping the trained model fixed. We report the reference
configurations used for the reported results on both datasets in Table~\ref{tab:appendix-vae-hyperparameters}.

\begin{table}[t]
  \caption{Selected \model hyperparameters. Regular and transition chunk
  strides are measured in windows; batch sizes count training chunks.}
  \label{tab:appendix-vae-hyperparameters}
  \centering
  \scriptsize
  \setlength{\tabcolsep}{4pt}
  \begin{tabular}{@{}lcc@{}}
    \toprule
    Hyperparameter & Drone & DAMADICS \\
    \midrule
    Sampling rate (Hz) & $0.5$ & $1$ \\
    Window duration / stride (s) & $32/32$ & $16/16$ \\
    Samples per window & $16$ & $16$ \\
    Training chunk length & $8$ & $8$ \\
    Training chunk stride & $8$ & $8$ \\
    Latent dimension per node & $8$ & $8$ \\
    Hidden dimension & $256$ & $256$ \\
    Hidden layers per module & $2$ & $2$ \\
    Batch size & $256$ & $256$ \\
    Optimizer & AdamW & AdamW \\
    Learning rate & $5\times10^{-4}$ & $5\times10^{-4}$ \\
    Weight decay & $0$ & $0.1$ \\
    Gradient clipping norm & $1.0$ & $1.0$ \\
    \midrule
    Full / masked reconstruction weights & $1/1$ & $1/1$ \\
    $z$ KL weight & $0.01$ & $0.01$ \\
    $\epsilon$ KL weight & $0.01$ & $0.1$ \\
    Masked-target latent KL weight & $0.01$ & $0.1$ \\
    Training epochs & $500$ & $500$ \\
    \bottomrule
  \end{tabular}
\end{table}

\shortsectionBf{Moirai baseline}
We report the settings of the
Moirai 1.1-R Small model used in the  RQ1 results and
reconstruction plots in Table~\ref{tab:appendix-moirai-hyperparameters}. Patch size equals the number of samples
per window. The aggregate RQ1 comparison additionally aggregates the other
model sizes and hyperparameter configurations.

\begin{table}[b]
  \caption{Hyperparameters of the reported Moirai model.}
  \label{tab:appendix-moirai-hyperparameters}
  \centering
  \scriptsize
  \setlength{\tabcolsep}{5pt}
  \begin{tabular}{@{}ll@{}}
    \toprule
    Hyperparameter & Value \\
    \midrule
    Pretrained model & Moirai 1.1-R Small \\
    Sampling rate & $0.5\,\mathrm{Hz}$ \\
    Window duration / stride & $32/32\,\mathrm{s}$ \\
    Patch size & $16$ samples \\
    Training chunk length & $8$ windows \\
    Optimizer & AdamW \\
    Learning rate & $5\times10^{-7}$ \\
    Weight decay & $0.1$ \\
    Gradient clipping norm & $1.0$ \\
    Fine-tuning epochs & $20$ \\
    \bottomrule
  \end{tabular}
\end{table}

\shortsectionBf{Computing environment}
All models were trained and tested on a Linux server with two AMD EPYC 9534 64-core processors,
 and two NVIDIA L40S GPUs with approximately $48\,\mathrm{GB}$ of memory each.

\bibliographystyle{IEEEtran}
\bibliography{bibliography}

\end{document}